\documentclass[10pt,twocolumn,letterpaper]{article}

\usepackage[margin=0.75in,columnsep=0.25in]{geometry}
\usepackage[T1]{fontenc}
\usepackage{mathptmx}
\usepackage[scaled=0.92]{helvet}
\usepackage{courier}
\usepackage{amsmath,amssymb}
\usepackage{amsthm}
\usepackage{bm}
\usepackage{graphicx}
\usepackage{booktabs}
\usepackage{subcaption}
\usepackage{multirow}
\usepackage{algorithm}
\usepackage{algpseudocode}
\usepackage[numbers,sort&compress]{natbib}
\usepackage{xcolor}
\usepackage{xurl}
\usepackage[colorlinks=true,linkcolor={blue!60!black},citecolor={blue!60!black},urlcolor={blue!60!black}]{hyperref}
\usepackage[nameinlink]{cleveref}
\usepackage{authblk}

\theoremstyle{plain}
\newtheorem{proposition}{Proposition}
\newtheorem{lemma}{Lemma}

\newtheorem*{propositionrestated}{Proposition~\ref*{prop:decomp}}
\newtheorem*{lemmarestated}{Lemma~\ref*{lem:budget}}
\theoremstyle{remark}
\newtheorem*{remark}{Remark}

\newcommand{\Description}[1]{}
\newcommand{\BibTeX}{\rm B\kern-.05em{\sc i\kern-.025em b}\kern-.08em\TeX}

\title{Beyond Value Prediction: Local Action Fidelity in Centralized Action-Value Critics for Multi-Agent Continuous Control}

\author{Manas Shil}
\author{G N Pillai}
\author{Manu Kumar Gupta}
\affil{Mehta Family School of Data Science and Artificial Intelligence\\
	Indian Institute of Technology Roorkee, Roorkee 247667, India}
\affil{\texttt{manas\_s@mfs.iitr.ac.in}, \texttt{gn.pillai@mfs.iitr.ac.in}, \texttt{manu.gupta@mfs.iitr.ac.in}}

\date{}

\begin{document}

\maketitle

\begin{abstract}
Centralized critics are widely used in cooperative continuous-control multi-agent reinforcement learning, since coordinated policy improvement depends on estimating how joint actions shape future return. Strong task performance, however, only shows that the overall actor-critic system has learned a useful policy; it does not reveal whether the centralized critic faithfully represents the local action structure that drives policy updates. We therefore ask whether a critic that captures broad return variation can also reliably distinguish the consequences of nearby changes in individual agents' actions. We examine centralized action-value critics at three levels: global return agreement, within-state action ordering, and local action fidelity, measured by the sign agreement between the critic's action gradient and measured return gradient. Our analysis reveals a clear separation across these levels: critics achieve strong global return agreement, yet their within-state action ordering and local action fidelity remain only marginally above chance on average. Intervention experiments show that locally return-improving directions exist, but critic-derived gradients fail to identify them reliably, indicating the practical relevance of the critic's local action fidelity for policy improvement. Motivated by these findings, we introduce Counterfactual Action-Response Alignment (CARA), a critic regularization mechanism that estimates agent-specific return sensitivity through controlled counterfactual action perturbations and encourages the critic's action response to match these empirical estimates. Averaged over cooperative MaMuJoCo benchmarks, CARA raises the local action fidelity of MASAC and MATD3 by $8.6$ and $6.4$ percentage points, and their final evaluation return by $22\%$ and $16\%$. These results highlight a gap between successful value prediction and local action fidelity, suggesting that aligning the critic's action response with empirical return sensitivities can help narrow this gap and provide more reliable signals for policy improvement.
\end{abstract}


\section{Introduction}

Cooperative continuous-control problems require multiple agents to coordinate their control inputs to achieve a shared objective. Multi-agent reinforcement learning (MARL) provides a framework for learning such coordinated behaviour through interaction with the environment, with applications ranging from wind-farm control \cite{monroc2024wfcrl} to bimanual dexterous manipulation \cite{chen2022bidexhands} and cooperative object transportation by humanoid teams \cite{gao2024coohoi}, and many more. A central difficulty in MARL is that each agent usually decides from its own local view, yet the outcome of its action depends on what the rest of the team does. Since the other agents keep changing their policies as they learn, the conditions any one agent faces keep shifting too, so from its own point of view the learning problem is non-stationary.

Centralized training with decentralized execution (CTDE), first formulated for decentralized planning \cite{oliehoek2008optimal, kraemer2016multi}, is a common way to deal with this non-stationarity. Under CTDE, agents can draw on extra information while they are being trained but must act on their own local observations once deployed, and the paradigm has since become a standard choice in continuous-control MARL \cite{lowe2017multi, peng2021facmac}. Actor--critic methods usually realize it through a centralized critic, which scores joint actions using either the global state or the observations of all agents. Multi-agent deep deterministic policy gradient (MADDPG) \cite{lowe2017multi} was among the first to apply this design to continuous actions, training each agent's policy with a critic that also sees what the other agents do, while Counterfactual Multi-Agent Policy Gradients (COMA) \cite{foerster2018counterfactual} uses a centralized critic to compute a counterfactual baseline that marginalizes out a single agent's action, addressing multi-agent credit assignment. Several methods have since extended this design to continuous control. Multi-agent twin delayed deep deterministic policy gradient (MATD3) \cite{ackermann2019reducing} adds a second centralized critic to curb value overestimation similar to TD3 \cite{fujimoto2018addressing}, while multi-agent soft actor-critic (MASAC) \cite{bettini2024benchmarl} carries soft actor-critic \cite{haarnoja2018soft} over to the same centralized-critic setup and pairs it with maximum-entropy agent policies. Factored multi-agent centralised policy gradients (FACMAC) \cite{peng2021facmac} instead factorizes the centralized critic and optimizes the policies over the joint action space. In these continuous control methods, the centralized critic evaluates the joint action during training, as CTDE permits, while each agent's policy is updated according to how the critic's value changes along that agent's own action.

Having centralized information, however, does not ensure that the critic captures these action-dependent relationships correctly. Prior work has shown that centralizing the critic is not always beneficial: once trained, a centralized critic yields the same expected policy gradient as a decentralized one, but its gradient has higher variance because it also depends on the actions sampled by the other agents \cite{lyu2021contrasting}. Conditioning the critic on the global state brings further problems under partial observability, introducing bias and additional variance into the policy updates \cite{lyu2023centralized}. Work on single-agent learning reports similar problems. A small Bellman error does not mean the value function is accurate \cite{fujimoto2022trust}, and in deep policy-gradient methods the learned value function often fits the true values poorly, while the estimated gradients agree only weakly with the true gradient \cite{ilyas2020closer}. In continuous control, D'Oro and Ja\'{s}kowski \cite{doro2020mage} point out a related mismatch: the critic is trained to predict expected return, yet the policy is improved through the critic's action gradient. Their method, MAGE, addresses this by learning action-gradient targets with a learned dynamics model. For multi-agent systems, Wang et al. \cite{wang2026continuous} use Value Gradient Iteration within a continuous-time HJB formulation to improve the gradient of a centralized state-value function. Their concern is how faithfully \(V(x)\) tracks the variation with respect to the system state through \(\nabla_x V(x)\). Centralized actor--critic methods for continuous control also rely on a complementary kind of local information: how the action-value critic changes as each agent's own action changes in the same state. This leaves an open and largely unexamined question: \textbf{does a critic that predicts broad return variation well also faithfully distinguish the consequences of changing an individual agent's action at the same decision point?} The two properties need not coincide. A critic can rank favorable states above unfavorable ones, and so agree closely with realized returns overall, while still misordering nearby actions within the same state, which is exactly the information that local policy improvement relies on. Our focus is therefore the agent-specific action structure of \(Q(s,\mathbf{a})\), characterized through \(\nabla_{a_i}Q(s,\mathbf{a})\), rather than the state-gradient structure of a centralized value function. Our analysis in this paper therefore concerns methods whose  actors are updated via \(\nabla_{a_i}Q(s,\mathbf{a})\) such as MADDPG, MATD3, MASAC and FACMAC. Methods that uses centralized state-value critic, such as MAPPO, do not differentiate the critics with respect to actions and thus fall outside the scope of the paper.

We study this question by examining centralized action-value critics at three increasingly local levels. Global return agreement measures how well critic values track empirical returns across widely varying state--action samples. Within-state action ordering asks whether the critic correctly ranks alternative joint actions in the same state. Local action fidelity tests whether the critic's response to a small change in one agent's action matches the sign of the measured return gradient. Across cooperative continuous-control tasks, and for both stochastic and deterministic centralized learners, the three levels separate clearly: critics achieve strong global return agreement, yet their within-state action ordering and local action fidelity remain only marginally above chance on average. This gap is not a numerical artifact, since finite-difference evaluations of the critic agree closely with its analytic action gradients; rather, the learned critic surface itself misrepresents how return changes with an agent's action. Intervention experiments further show why this matters: locally return-improving directions can exist even when the directions suggested by the critic fail to identify them reliably.

Motivated by these findings, we introduce \textbf{Counterfactual Action-Response Alignment (CARA)}, a critic regularization mechanism that improves the local action response of a centralized critic. During training, CARA perturbs one agent's action while keeping its teammates' actions fixed, and estimates the resulting change in return from short counterfactual rollouts. These empirical estimates act as an auxiliary target alongside the standard temporal-difference objective, and an adaptive gradient budget keeps their influence at a fixed fraction of the TD gradient throughout training. Unlike MAGE \cite{doro2020mage}, CARA requires no learned dynamics model, since its targets come directly from controlled interaction with the environment. COMA \cite{foerster2018counterfactual} also relies on counterfactuals, but uses them to assign credit among agents rather than to shape how the centralized critic responds to each agent's action. In summary, our main contributions are:
\begin{itemize}
	\item We propose a diagnostic view of centralized action-value critics that separates global return agreement, within-state action ordering, and local action fidelity, and we show that accurate value prediction does not by itself imply local action fidelity.
	
	\item We show that this gap matters in practice: return-improving local directions often exist, yet the critic's action gradients frequently fail to identify them.
	
	\item We introduce \textbf{CARA}, a critic regularization mechanism that estimates agent-specific return sensitivity from paired counterfactual action perturbations and aligns the critic's local action response with these estimates, while keeping the standard temporal-difference objective.
	
	\item Averaged over cooperative MaMuJoCo benchmarks, CARA raises the local
	action fidelity of two standard centralized actor--critic baselines,
	MASAC and MATD3, by $8.6$ and $6.4$ percentage points, and their final
	evaluation return by $22\%$ and $16\%$. These results show that a
	critic can predict values well and still misjudge local action
	effects, and that aligning its action response with measured return
	sensitivities narrows this gap and gives the policy a more reliable
	signal to improve on.
\end{itemize}

\section{Related Work}

Centralized training with decentralized execution (CTDE) is widely used in cooperative MARL \cite{oliehoek2008optimal, kraemer2016multi}. In centralized actor--critic methods, the critic uses global state information or joint observations and actions during training, while each agent selects actions from its local information at execution. MADDPG \cite{lowe2017multi}, COMA \cite{foerster2018counterfactual}, MATD3 \cite{ackermann2019reducing}, MASAC \cite{bettini2024benchmarl}, and FACMAC \cite{peng2021facmac} adopt this general approach. Since every policy update passes through the critic, earlier work has examined how good a guide it is, mostly along two lines: how much variance its gradient signal carries, and how accurate its value gradients are.

The first line views the critic as a source of noisy gradient estimates. Lyu et al.~\cite{lyu2021contrasting} prove that a centralized critic yields the same expected policy gradient as a decentralized one, yet with higher variance, since its value also depends on the actions the other agents happen to sample. Their later analysis adds that conditioning the critic on the state introduces bias and further variance when the environment is partially observable \cite{lyu2023centralized}. Kuba et al.~\cite{kuba2021settling} find that policy-gradient variance grows with the number of agents and derive an optimal baseline, while PERLA \cite{jafferjee2025taming} lowers the variance of centralized critic estimates by sampling the teammates' actions. All of these make updates more stable, but they accept the critic's values as they are and never test whether those values are right at the local level.

A second line of research concerns the accuracy of the derivatives used for policy improvement. In deterministic and reparameterized actor--critic methods, the policy is updated along the critic's action gradient \cite{silver2014deterministic}, so errors in this gradient change the direction of the update even when value prediction appears satisfactory. MAGE \cite{doro2020mage} addresses this in single-agent control by constructing action-gradient targets through a learned dynamics model. In multi-agent control, Value Gradient Iteration refines the state gradient $\nabla_x V(x)$ of a centralized value function within a continuous-time HJB formulation \cite{wang2026continuous}.

In this paper, we study the critic's local action fidelity: how faithfully a centralized critic represents an individual agent's action response, $\nabla_{a_i}Q(s,\mathbf{a})$, at a fixed state with the teammates' actions held fixed. This is a different question from reducing the variance of policy-gradient estimates or improving the state gradient of a value function. It also differs from the derivative-learning methods above, which either assume a single agent or build their targets from a learned dynamics model. We evaluate the critic's local action fidelity by comparing its response with the return differences observed under paired counterfactual action perturbations. CARA then uses these measured differences to regularize the critic's action response. 

\section{Preliminaries} In this section, we discuss the preliminaries for this paper. \label{sec:prelim}

\subsection{Cooperative Markov Games}
We consider a cooperative, partially observable Markov game
\cite{littman1994markov,lowe2017multi} given by the tuple
$(\mathcal{I},\mathcal{S},\{\mathcal{A}_i\}_{i\in\mathcal{I}},
\mathcal{P},R,\{\Omega_i\}_{i\in\mathcal{I}},\mathcal{O},
\rho_0,\gamma)$.
Here $\mathcal{I}=\{1,\ldots,N\}$ is the set of agents and
$\mathcal{S}$ is the global state space. Agent $i$ acts in
$\mathcal{A}_i\subseteq\mathbb{R}^{n_i}$ and receives
observations from $\Omega_i$. The initial state is drawn from
$\rho_0$, and $\mathcal{O}(\mathbf{o}\mid s)$ gives the
observations that the agents receive in state $s$.

At every step, agent $i$ sees a local observation $o_i$ and
samples an action from $\pi_i(a_i\mid o_i)$. The individual
actions make up the joint action
$\mathbf{a}=(a_1,\ldots,a_N)\in\mathcal{A}=\prod_i\mathcal{A}_i$,
which we write as $\mathbf{a}=(a_i,\mathbf{a}_{-i})$ when one
agent has to be separated from its teammates. Since the agents
sample independently, the joint policy factorizes as
$\boldsymbol{\pi}(\mathbf{a}\mid\mathbf{o})
=\prod_i\pi_i(a_i\mid o_i)$, and the next state follows
$s_{t+1}\sim\mathcal{P}(\cdot\mid s_t,\mathbf{a}_t)$.
The task is fully cooperative, so every agent receives the same
team reward $r_t=R(s_t,\mathbf{a}_t)$, and the team maximizes
\begin{equation}
	\label{eq:objective}
	J(\boldsymbol{\pi})
	=
	\mathbb{E}_{\boldsymbol{\pi}}
	\left[\sum_{t=0}^{\infty}\gamma^t r_t\right],
	\qquad \gamma\in[0,1),
\end{equation}
where the expectation is taken over the initial state, the
observations, the transitions, and the action sampling. A
deterministic policy is written as $a_i=\mu_i(o_i)$.

\subsection{Centralized Training with Decentralized Execution}
In CTDE, each actor relies only on local information once it
is deployed, while its critic may use extra information during
training \cite{lowe2017multi}. We write $x$ for the critic's
centralized input, which holds either the global state or the
concatenated observations of all agents. A centralized critic
$Q_\phi(x,\mathbf{a})$ approximates the joint action value
\begin{equation}
	Q^{\boldsymbol{\pi}}(s,\mathbf{a})
	=
	\mathbb{E}_{\boldsymbol{\pi}}
	\left[
	\sum_{t=0}^{\infty}\gamma^t r_t
	\,\middle|\,
	s_0=s,\mathbf{a}_0=\mathbf{a}
	\right]
\end{equation}
and is trained on transitions from a replay buffer
$\mathcal{D}$ by minimizing
$\mathcal{L}_{\mathrm{TD}}(\phi)=\mathbb{E}_{\mathcal{D}}
\bigl[(Q_\phi(x,\mathbf{a})-y)^2\bigr]$, where $y$ is a
bootstrapped target held fixed during the update. Seeing the
joint action lets the critic account for what the teammates
did, although its target still shifts as their policies change. Throughout, "centralized critic" refers to this action-value critic.

The actors learn through the critic. Let $Q_{\mathrm{act}}$ be
the critic that the actors differentiate. With the teammates'
actions $\mathbf{a}_{-i}$ held fixed, agent $i$ is updated with
\begin{equation}
	\nabla_{\theta_i}J
	=
	\mathbb{E}_{\mathcal{D},\boldsymbol{\varepsilon}}
	\left[
	\left(\frac{\partial a_i}{\partial\theta_i}\right)^{\!\top}
	\nabla_{a_i}Q_{\mathrm{act}}(x,a_i,\mathbf{a}_{-i})
	\right],
\end{equation}
where $a_i=\mu_{\theta_i}(o_i)$ for a deterministic actor and
$a_i=f_{\theta_i}(\varepsilon_i;o_i)$ for a reparameterized
stochastic one. Since $\theta_i$ reaches the critic only through
$a_i$, everything the critic contributes to agent $i$'s update
is carried by the per-agent action gradient
\begin{equation}
	g_i^Q(x,\mathbf{a})
	=
	\nabla_{a_i}Q_{\mathrm{act}}(x,\mathbf{a}),
\end{equation}
which is the quantity our analysis examines.

We study the two widely used CTDE baselines-- MASAC and MATD3. MASAC regresses its critics onto a soft target built
from a separate value network and updates stochastic actors
through $Q_{\mathrm{act}}=\min_k Q_{\phi_k}$ together with an
entropy term, so it learns a soft value rather than the
reward-based $Q^{\boldsymbol{\pi}}$. MATD3 uses the clipped
double-Q target with target-policy smoothing and updates
deterministic actors through $Q_{\mathrm{act}}=Q_{\phi_1}$.
We refer readers to \cite{haarnoja2018soft,bettini2024benchmarl}
and \cite{ackermann2019reducing} for the full update rules.

\subsection{Return Estimates and Probe Contexts}
We compare the critic with empirical discounted returns. A
rollout starts from a fixed physical state with a prescribed
first joint action, after which the agents follow the frozen
continuation policies for $H$ steps. Its return is
\begin{equation}
	G_H=\sum_{t=0}^{H-1}\gamma^t r_t.
\end{equation}
With $K_{\mathrm{diag}}$ repeated continuations, the empirical mean and its
Monte Carlo standard error are
\begin{equation}
	\widehat G
	=
	\frac{1}{K_{\mathrm{diag}}}\sum_{\ell=1}^{K_{\mathrm{diag}}}G_{H,\ell},
	\qquad
	\mathrm{SE}(\widehat G)
	=
	\frac{s_G}{\sqrt{K_{\mathrm{diag}}}},
\end{equation}
where $s_G$ is the sample standard deviation of the $K_{\mathrm{diag}}$
returns. $\widehat G$ serves as a finite-horizon empirical
reference rather than an exact estimate of
$Q^{\boldsymbol{\pi}}$.

Probe states are collected from the current policies at each
diagnostic checkpoint. A probe context
$c\in\{1,\ldots,C\}$ fixes a state, a focal agent, and that
agent's action, and every agent serves once as the focal agent.
In each context we draw $M$ teammate-action realizations,
sampled from $\boldsymbol{\pi}_{-i}$ for MASAC and as
$\operatorname{clip}_{\mathcal{A}}\bigl(
\boldsymbol{\mu}_{-i}(\mathbf{o}_{-i})+\boldsymbol{\epsilon}_{-i}
\bigr)$ with
$\boldsymbol{\epsilon}_{-i}\sim\mathcal{N}(0,\sigma_{\mathrm{eval}}^{2}I)$
for MATD3. We write $Q_{cm}$ and $\widehat G_{cm}$ for the
critic prediction and the empirical return of realization $m$
in context $c$.

\subsection{Global Return Agreement}
The first question is whether the critic gets the overall value
landscape right. We answer it with the Spearman correlation
between critic values and empirical returns, pooled over every
probe context and teammate realization:
\begin{equation}
	\rho_{\mathrm{pooled}}
	=
	\rho_S
	\left(
	\{Q_{cm}\}_{c,m},
	\{\widehat G_{cm}\}_{c,m}
	\right).
\end{equation}
We call this agreement global because the pooled sample mixes
many different states and focal agents. A high
$\rho_{\mathrm{pooled}}$ means that the critic tends to give
larger values to situations that later earn larger returns. It
says little about which teammate action is better within a given
state, since most of the spread in the pooled sample can come
from differences between contexts. We also report Pearson correlation, which measures linear
association between critic predictions and empirical returns.

To make this precise, let $\bar Q_c$ and $\bar G_c$ be the means
of context $c$ over its $M$ realizations. We write
$\rho_{\mathrm{between}}^{P}$ for the Pearson correlation of
these context means and $\rho_{\mathrm{within}}^{P}$ for the
Pearson correlation of the centered values $Q_{cm}-\bar Q_c$ and
$\widehat G_{cm}-\bar G_c$. The shares of variance that lie
between contexts are
\[
\eta_Q =
\frac{\operatorname{Var}_c(\bar Q_c)}
{\operatorname{Var}_{c,m}(Q_{cm})},
\qquad
\eta_G =
\frac{\operatorname{Var}_c(\bar G_c)}
{\operatorname{Var}_{c,m}(\widehat G_{cm})},
\]
with all moments taken under uniform sampling of contexts and
their $M$ realizations.

\begin{proposition}\label{prop:decomp}
	Assume that the total, between-context, and
	within-context variances are positive. Then
	\begin{equation}
		\rho_{\mathrm{pooled}}^{P}
		=
		\sqrt{\eta_Q\eta_G}\,
		\rho_{\mathrm{between}}^{P}
		+
		\sqrt{(1-\eta_Q)(1-\eta_G)}\,
		\rho_{\mathrm{within}}^{P}.
	\end{equation}
	Since $|\rho_{\mathrm{within}}^{P}|\le 1$, it follows that
	\begin{equation}
		\left|
		\rho_{\mathrm{pooled}}^{P}
		-
		\sqrt{\eta_Q\eta_G}\,
		\rho_{\mathrm{between}}^{P}
		\right|
		\le
		\sqrt{(1-\eta_Q)(1-\eta_G)}.
	\end{equation}
\end{proposition}

This decomposition separates pooled Pearson correlation into
between-context and within-context contributions
\cite{robinson1950ecological}. The proof is given in Appendix~\ref{app:proof-decomp}. The within-context term carries weight
$\sqrt{(1-\eta_Q)(1-\eta_G)}$, which is close to zero when most
of the variation lies between contexts. High global agreement
alone does not establish reliable within-state action
ordering. The following subsections examine action ordering
and local action fidelity directly.

\subsection{Within-State Action Ordering}
Within-state action ordering asks whether the critic ranks
alternative teammate actions correctly when the state and the
focal action are held fixed. Realizations $m$ and $n$ in
context $c$ are ordered correctly when
\begin{equation}\label{eq:Acmn}
	A_{c,mn}
	=
	\mathbf{1}
	\left[
	(Q_{cm}-Q_{cn})
	(\widehat G_{cm}-\widehat G_{cn})>0
	\right],
\end{equation}
and the pairwise ordering accuracy over all contexts is
\begin{equation}
	A_{\mathrm{pair}}
	=
	\frac{1}{C\binom{M}{2}}
	\sum_{c=1}^{C}\sum_{m<n}A_{c,mn}.
\end{equation}
Ties receive no credit under this strict definition. Because both realizations in a pair share the same context, the
context mean cancels in $Q_{cm}-Q_{cn}$ and in
$\widehat G_{cm}-\widehat G_{cn}$. $A_{c,mn}$ therefore asks only
whether the critic and the return agree on which of the two
teammate actions sits higher relative to the average of its
context, which is the part that Proposition~\ref{prop:decomp}
found to be almost invisible in $\rho_{\mathrm{pooled}}$. Since the $M$ teammate realizations in a context are sampled from
the teammates' action distribution, $\bar Q_c$ is the critic's
average value over typical teammate behavior at that state and
focal action. The difference $\widetilde Q_{cm}=Q_{cm}-\bar Q_c$
then measures how much better or worse the critic rates
realization $m$ than that average. In the multi-agent advantage decomposition of
\cite{kuba2022trust}, this is the teammates' share of the joint
advantage. $A_{\mathrm{pair}}$ thus tells us how often the critic
orders these advantages correctly. If the critic's ordering inside
a context has nothing to do with the returns, each pair comes out
right with probability $1/2$, which makes $0.5$ the chance level.

\subsection{Local Action Fidelity}
Local action fidelity asks whether the critic gets the direction
right: if one agent's action is nudged slightly, does the return
move the way the critic predicts? For coordinate $j$ of agent
$i$, the critic's prediction is the slope
\begin{equation}
	g_{i,j}^{Q}(x,\mathbf{a})
	=
	\frac{\partial Q_{\mathrm{act}}(x,\mathbf{a})}
	{\partial a_{i,j}}.
\end{equation}
To estimate the local return slope, we perturb the focal action in both
directions by
$
	a_i^{\pm}
	=
	\operatorname{clip}_{\mathcal{A}_i}
	(a_i\pm\delta e_j),
$
where $\delta>0$ is the perturbation radius and $e_j$ is the
$j$th unit vector. Both branches start from the same physical
state with the teammates' first actions fixed at
$\mathbf{a}_{-i}$. They use the common random numbers, so any difference in their returns comes from the perturbations rather than from the rollout noise; after the first
step, each branch acts on its own observations. The measured
slope is
\begin{equation}
	\widehat g_{i,j}
	=
	\frac{
		\widehat G(a_i^+,\mathbf{a}_{-i})
		-
		\widehat G(a_i^-,\mathbf{a}_{-i})
	}{
		a_{i,j}^{+}-a_{i,j}^{-}
	},
\end{equation}
whose denominator equals $2\delta$ unless a branch is clipped at
an action bound. It is a finite-difference slope of the
empirical return, not the exact derivative of the
infinite-horizon return.

A case is the state and focal agent of one probe context, together
with a first-step joint action $\mathbf{a}$ sampled from the evaluated
policy and one action coordinate $j$. We call a case valid when the perturbation actually moves
the action, $a_{i,j}^{+}\neq a_{i,j}^{-}$, so that
$\widehat g_{i,j}$ is defined. For the experiments we use
a stricter, symmetric rule and keep only cases in which
$a_{i,j}$ is at least $\delta$ from both bounds, so neither
branch is clipped. Over the set $\mathcal{V}$ of valid cases,
\begin{equation}
	\widehat{\mathrm{LAF}}
	=
	\frac{1}{|\mathcal{V}|}
	\sum_{v\in\mathcal{V}}
	\mathbf{1}
	\left[
	\operatorname{sign}(g_v^Q)
	=
	\operatorname{sign}(\widehat g_v)
	\right].
\end{equation}
Since each coordinate is scored separately, the definition
covers multidimensional actions. Guessing the sign at random
gives $0.5$ in expectation.

Under stochastic rollouts, we check whether the measured return direction can be distinguished from Monte Carlo noise. Let $\Delta_\ell=G_{H,\ell}^{+}-G_{H,\ell}^{-}$ denote the paired return difference in repetition $\ell$. From $K_{\mathrm{diag}}$ independent repetitions, we compute the mean $\bar\Delta$ and sample standard deviation $s_\Delta$ of these differences. We then test whether the mean paired return difference is zero using the statistic $t_\Delta=\bar\Delta\sqrt{K_{\mathrm{diag}}}/s_\Delta$, with $K_{\mathrm{diag}}-1$ degrees of freedom. A case is considered \textbf{resolved} when the two-sided paired $t$-test gives $p<0.05$. This means that the average return difference between the two perturbed actions is distinguishable from zero after accounting for the variation across repeated rollouts. These cases provide a clearer empirical reference for assessing whether the critic correctly predicts the direction of the return change.

\subsection{Critic-Guided Action Changes}
LAF checks the sign of the critic's slope, not whether acting on it
helps. In a valid case, we shift the whole focal action along a sign
vector $\mathbf d\in\{-1,+1\}^{n_i}$,
\begin{equation}
	a_i^{\mathbf d}
	=
	\operatorname{clip}_{\mathcal A_i}\bigl(a_i+\delta\,\mathbf d\bigr),
\end{equation}
with the teammates' first actions fixed at $\mathbf a_{-i}$. The
direction comes from the critic, $\operatorname{sign}(g_i^Q)$, from
random signs, or from the measured slopes,
$\operatorname{sign}(\widehat{\mathbf g}_i)$. The shifted and original
actions are rolled out from the same state with shared continuation
noise. A
shift counts as a success when its mean paired gain over $R$
continuations is positive,
\begin{equation}
	\Delta G_{\mathbf d}
	=
	\frac1R\sum_{r=1}^{R}
	\Bigl(G_r(a_i^{\mathbf d},\mathbf a_{-i})-G_r(a_i,\mathbf a_{-i})\Bigr)>0,
\end{equation}
and the improvement rate of a rule is the share of cases in which it
succeeds; the random rule is the
baseline. Stochastic learners are scored on fresh seeds. For
deterministic learners, the measured direction is found at $\delta$
and tested at a smaller radius $\delta'$.
\section{Diagnosing Centralized Critics}
\label{sec:diagnosis}

We now measure how faithful trained centralized critics are at
each of the three levels defined in Section~\ref{sec:prelim}.

We train the widely used centralized critic baselines MASAC and MATD3 on 5 MaMuJoCo tasks, Hopper 3x1,
HalfCheetah 6x1, Halfcheetah 2x3, Walker 2x3, Ant 4x2 and on
PettingZoo MultiWalker. At every diagnostic checkpoint, we
collect fresh probe states from the current policies, let each
agent act once as the focal agent, and draw $M=16$ teammate
realizations per context. The perturbation radius is
$\delta=0.05$. Empirical values are computed with horizons $H\in\{100,200,500\}$
($\gamma=0.99$), and each metric is averaged over the three horizons. The metrics are nearly identical across the horizons, so averaging over $H$ does not change the result of the diagnosis.
Since $\gamma^{500}\approx0.007$, the first $500$ steps already carry
more than $99\%$ of the total discounted weight, so $H=500$ is close to
the infinite-horizon return of Eq.~\eqref{eq:objective}. Each metric is averaged over checkpoints within a
seed, and we report the mean and standard deviation across
$10$ seeds. The full results of every experiment are in Appendix~\ref{app:diagnosis}.

\subsection{Global Return Agreement Is Strong}
Critic values track the empirical returns well. Across all
environments and both algorithms, $\rho_{\mathrm{pooled}}$ lies
between 0.62 and 0.77 and $\rho_{\mathrm{pooled}}^{P}$ between
0.68 and 0.89. On this measure alone, the critics appear to have
learned the broad shape of the return.

Proposition~\ref{prop:decomp} explains where this agreement comes
from. In every setting we evaluated, at least 99.9\% of the
critic's variance and 98.9\% of the return variance sit between
contexts ($\eta_Q\ge 0.9991$, $\eta_G\ge 0.9896$). The
within-context term can therefore shift
$\rho_{\mathrm{pooled}}^{P}$ by at most 0.003, and the Spearman
correlation of the centered values is small, between 0.006 and
0.113. The global agreement comes almost entirely from separating
contexts. That does not make the remaining part negligible.
Anything constant within a context has no action gradient and
never reaches the actor, so this small part is exactly what
policy updates depend on, and Section~\ref{sec:diag-intervention}
shows that it is large enough to change returns.

\subsection{Within-State Action Ordering Is at Chance}
Once the context is fixed, this agreement disappears.
$A_{\mathrm{pair}}$ lies between 0.475 and 0.536 across all
environments and both algorithms, close to the chance level of
0.5, even where the global correlation is high. Restricting the
comparison to pairs whose returns differ by more than 1.96
combined standard errors does not help, as accuracy remains
between 0.49 and 0.59.

\subsection{Local Action Fidelity Is at Chance}
The critic's slope fares no better than its ordering. Across all
environments and both algorithms, LAF lies between 0.475 and 0.509,
and the rank correlation between $g^Q$ and $\widehat g$ remains
below 0.03. This is not a matter of noise in the measured slope.
For MASAC, on cases where the measured direction is \textbf{resolved}, LAF is still
between 0.45 and 0.50, including in a setting where more than two
thirds of all cases are resolved. The same holds on the quarter
of cases with the strongest return signal, even when only
unclipped, symmetric steps are kept (0.46 to 0.56).

Automatic differentiation is not the cause either. In at least
90\% of cases, the sign of $g^Q$ matches a finite difference of
the critic taken over the same $\pm\delta$ step. The gradient is
a faithful reading of the learned critic; what disagrees with the
return is the local slope of the critic itself.

\subsection{Critic-Guided Action Changes}
\label{sec:diag-intervention}
Finally, we ask whether this gap matters when actions are actually
changed, using the test of Section~\ref{sec:prelim}. MATD3 is deterministic, so rerunning a rollout with a new seed gives
the same trajectory, and the measured direction would end up being
judged on the very rollouts that produced it. To avoid this, we pick
the direction at $\delta=0.05$ and test it at $\delta'=0.02$.

Following the critic improves the return in 43\% to 51\% of
cases, roughly as often as a random direction (43\% to 50\%). The
empirical direction does much better, succeeding in 62\% to 82\%
of cases and in 66\% to 94\% of resolved ones. \textbf{Centralized
critics thus learn which situations are good, but not which nearby actions are better.} The intervention test shows that
return-improving directions do exist, yet the critic fails to
pick them up. To find out whether this gap can be narrowed in
practice, we introduce Counterfactual Action-Response Alignment
(CARA), a simple regularizer for the centralized critic.

\section{Counterfactual Action-Response Alignment}
\label{sec:cara}

Counterfactual Action-Response Alignment (CARA) adds one term to
the critic loss. It compares how the critic responds to a small
change in an agent's action with how the return responds to the
same change, measured in paired simulator rollouts. Perturbations
are applied to one action coordinate at a time and cycle through
all coordinates of all agents, so the same procedure covers both
scalar and multidimensional action spaces. The critic is trained
with
\begin{equation}
	\mathcal L_{\mathrm{critic}}(\phi)
	=
	\mathcal L_{\mathrm{TD}}(\phi)
	+
	\lambda_u\,\mathcal L_{\mathrm{CARA}}(\phi),
	\label{eq:cara_objective}
\end{equation}
where $\phi$ collects the parameters of both critics, $u$ indexes
critic updates, and $\lambda_u$ is set from the relative gradient
norms of the two losses. CARA changes only the critic loss: the Bellman target and the
actor updates of the base algorithm stay as they are.

\subsection{Counterfactual Return Sensitivity}
\label{sec:cara_targets}

Each replay transition is stored with the simulator state needed
to restore its starting configuration exactly. On a CARA update, we select $N_a< B$ transitions
from the current minibatch of size $B$ and construct
a joint-action anchor $\mathbf a\sim\nu_\theta(\cdot\mid\mathbf o)$ at each
transition's observations, where $\nu_\theta$ is an
anchor distribution derived from the current policies.
Each anchor is held fixed across its positive and
negative perturbations and across repeated paired estimates. For each
anchor we choose a focal agent $i$ and one coordinate $j$ of its
action $a_i\in\mathcal A_i\subseteq\mathbb R^{n_i}$, cycling
through all coordinates of all agents across updates, and form
\begin{equation}
	\mathbf a^{\pm}
	=
	(a_i\pm\delta e_j,\ \mathbf a_{-i}),
	\label{eq:cara_perturbation}
\end{equation}
where $e_j$ is the $j$th unit vector of $\mathbb R^{n_i}$ and
$\delta$ is measured in the units of $\mathcal A_i$. When
$n_i=1$, this is simply $a_i\pm\delta$. We keep an anchor only if
both perturbed actions lie inside $\mathcal A_i$, so every step is
symmetric and no clipping occurs.

Every anchor gives rise to two simulator rollouts, the $+$ branch
and the $-$ branch. Both begin from the anchor's restored state
and differ only in their first joint action, which is
$\mathbf a^{+}$ for the $+$ branch and $\mathbf a^{-}$ for the
$-$ branch. From then on, all agents follow the current policies, which
stay fixed while the target is built. Any randomness in these
continuations, such as action sampling, is shared between the two
branches, while each branch still acts on its own observations.
Each branch is scored by an $h$-step bootstrapped return,
\begin{equation}
	G_{h}^{\pm}
	=
	\sum_{t=0}^{\tau^\pm-1}\gamma^t\widetilde r_t^{\pm}
	+
	b^{\pm}\gamma^{h}\,\bar U(x_h^{\pm}),
	\label{eq:cara_return}
\end{equation}
where $x_h^{\pm}$ is the centralized critic input reached after
$h$ steps in the corresponding branch, and $\bar U$ is the base
learner's own target estimate of the value that follows. Here $\tau^\pm\le h$ is the number of steps executed
in each branch. We set $b^\pm=1$ only when the branch
completes all $h$ steps without termination or truncation.
Otherwise, $b^\pm=0$ and the bootstrap term is omitted. The reward
$\widetilde r_t^{\pm}$ follows the base learner's convention.
One paired rollout then gives the slope estimate
$\widehat g=(G_h^{+}-G_h^{-})/2\delta$, a finite difference of a
bootstrapped return rather than an exact derivative.

For each anchor we draw $K=2$ independent paired estimates,
$\widehat g^{(1)}$ and $\widehat g^{(2)}$, with fresh randomness,
and take their mean $\bar g$ as the target. To keep the critic
from fitting noise, an anchor contributes only when both
estimates point the same way and their mean is large relative to
their disagreement,
\begin{equation}
	\operatorname{sign}(\widehat g^{(1)})
	=\operatorname{sign}(\widehat g^{(2)})\neq0,
	\qquad
	\frac{|\bar g|}{\tfrac12|\widehat g^{(1)}-\widehat g^{(2)}|}
	\ge\kappa.
	\label{eq:cara_consistency_filter}
\end{equation}
where $\kappa>0$ is a consistency threshold: the mean estimate
must be at least $\kappa$ times larger than half the gap between
the two estimates. When the two estimates coincide, the
denominator is zero and the anchor is always kept.

\subsection{Critic Response Regularization}
\label{sec:cara_regularizer}

For every retained anchor $v$, both critics are evaluated at the
same perturbed actions used in the simulator,
\begin{equation}
	D_{k,v}
	=
	\frac{Q_{\phi_k}(x_v,\mathbf a_v^{+})
		-Q_{\phi_k}(x_v,\mathbf a_v^{-})}{2\delta},
	\qquad k\in\{1,2\},
	\label{eq:cara_critic_slope}
\end{equation}
so that critic and rollout are compared over exactly the same
action interval. With $\mathcal B_u$ the retained anchors at
update $u$, the regularizer is
\begin{equation}
	\mathcal L_{\mathrm{CARA}}
	=
	\frac{1}{2|\mathcal B_u|}
	\sum_{v\in\mathcal B_u}\sum_{k=1}^{2}
	\ell_{\mathrm H}\!\left(\frac{D_{k,v}-\bar g_v}{\sigma_u}\right),
	\label{eq:cara_loss}
\end{equation}
where $\ell_{\mathrm H}$ is the Huber loss with unit threshold.
Targets, anchors, and the scale $\sigma_u$ are detached, so
gradients flow only through the critic evaluations in
\eqref{eq:cara_critic_slope}. The loss matches signed response
magnitudes rather than sign agreement alone. The scale $\sigma_u$
follows the typical size of the targets: it is initialized from
the median root-mean-square target over a few replay minibatches
and then updated after each CARA step as an exponential moving
average of the batch root-mean-square target, bounded below by
$\sigma_{\min}$. If no anchor passes the filter, the critic takes
an ordinary TD step.

\subsection{Horizon Calibration}
\label{sec:cara_calibration}

The horizon $h$ sets how far the return response is simulated
before the bootstrap $\bar U$ takes over. Short horizons are
cheap but rely on a value estimate whose own action response may
be wrong, while long horizons are costly and noisy. We therefore
pick $h$ once from a candidate set $\mathcal H$, during a warm-up
phase in which the base learner trains without CARA. On anchors
drawn at several warm-up snapshots, each candidate builds its
target exactly as in training. These targets are checked against
a reference slope from $R_{\mathrm{ref}}$ paired rollouts of
length $H_{\mathrm{ref}}\gg h$ without a bootstrap. Let
$\bar g^{\mathrm{ref}}$ be the mean of these reference slopes and
$\mathrm{SE}^{\mathrm{ref}}$ its standard error, i.e., their
sample standard deviation divided by $\sqrt{R_{\mathrm{ref}}}$.
An anchor is scored only if its reference direction is clear,
$|\bar g^{\mathrm{ref}}|>2\,\mathrm{SE}^{\mathrm{ref}}$, and it
passes the consistency filter. We then take the shortest
candidate whose sign agreement with the reference is within one
standard error of the best candidate's. The chosen horizon stays
fixed for the rest of training; Appendix~\ref{app:algorithm} lists the calibration
settings.

\subsection{Adaptive Regularization Weight}
\label{sec:cara_weight}

With a fixed weight, the pull of the regularizer would drift as
the TD error and the size of the response targets change over
training. Instead, on every CARA update we set the weight from the
gradients of the two losses with respect to the parameters of both
critics,
\begin{equation}
	\lambda_u
	=
	r_g\,
	\frac{\|\nabla_\phi\mathcal L_{\mathrm{TD}}\|_2}
	{\|\nabla_\phi\mathcal L_{\mathrm{CARA}}\|_2},
	\label{eq:cara_lambda}
\end{equation}
with $\lambda_u=0$ if the denominator is numerically zero. The
weight is held constant during backpropagation. Thus, $r_g$ directly sets the relative norm of the CARA
gradient on each regularized update. We choose $\lambda_u$ this way so that CARA can guide the critic
without taking over from TD learning. On every CARA update, most
of the gradient still comes from the TD loss, and CARA adds only
a small, fixed share on top. Lemma~\ref{lem:budget} states this
formally. 
\begin{lemma}\label{lem:budget}
	Let $\mathbf d=\nabla_\phi\mathcal L_{\mathrm{TD}}\neq\mathbf 0$ and
	$\mathbf c=\nabla_\phi\mathcal L_{\mathrm{CARA}}$ with
	$\mathbf c\neq\mathbf 0$, let $\lambda_u$ be given by
	\eqref{eq:cara_lambda} with $0<r_g<1$, and let
	$\mathbf g=\mathbf d+\lambda_u\mathbf c$ be the combined gradient.
	Then
	\begin{enumerate}
		\item[(i)] $\|\lambda_u\mathbf c\|_2=r_g\|\mathbf d\|_2$;
		\item[(ii)] $\mathbf d^{\top}\mathbf g\ge(1-r_g)\|\mathbf d\|_2^2>0$;
		\item[(iii)] the angle $\theta$ between $\mathbf g$ and $\mathbf d$
		satisfies $\sin\theta\le r_g$.
	\end{enumerate}
\end{lemma}

Part (ii) means that a gradient step on the combined loss still
lowers the TD loss to first order, at no less than $1-r_g$ times
the rate of a pure TD step. Part (iii) limits how far the update
can turn away from the TD direction, to an angle of at most
$\arcsin r_g$, which is small whenever $r_g$ is small. The TD loss
therefore stays the main objective, and CARA only tilts each
update within this limit. The guarantee applies to the raw
gradient, before any adaptive scaling by the optimizer, and
updates without a CARA term follow the TD loss alone. The proof
is given in Appendix~\ref{app:proof-budget}.
\subsection{Integration with Centralized Critic Update}
\label{sec:cara_training}
\begin{figure*}[!th]
	\centering
	\begin{subfigure}[t]{0.32\textwidth}
		\centering
		\includegraphics[width=\linewidth]{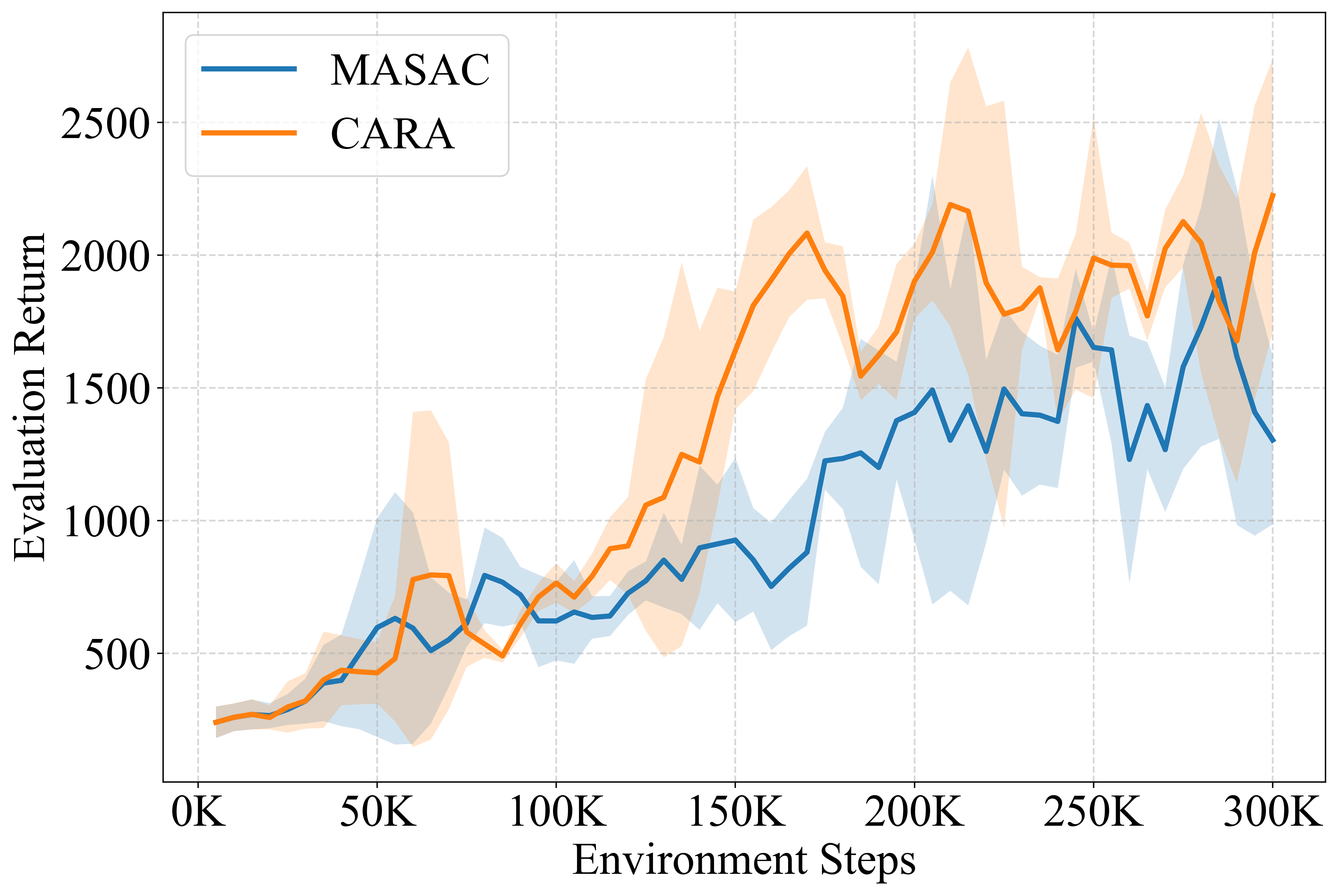}
		\caption{Hopper 3$\times$1}
		\label{fig:ret-hopper}
	\end{subfigure}\hfill
	\begin{subfigure}[t]{0.32\textwidth}
		\centering
		\includegraphics[width=\linewidth]{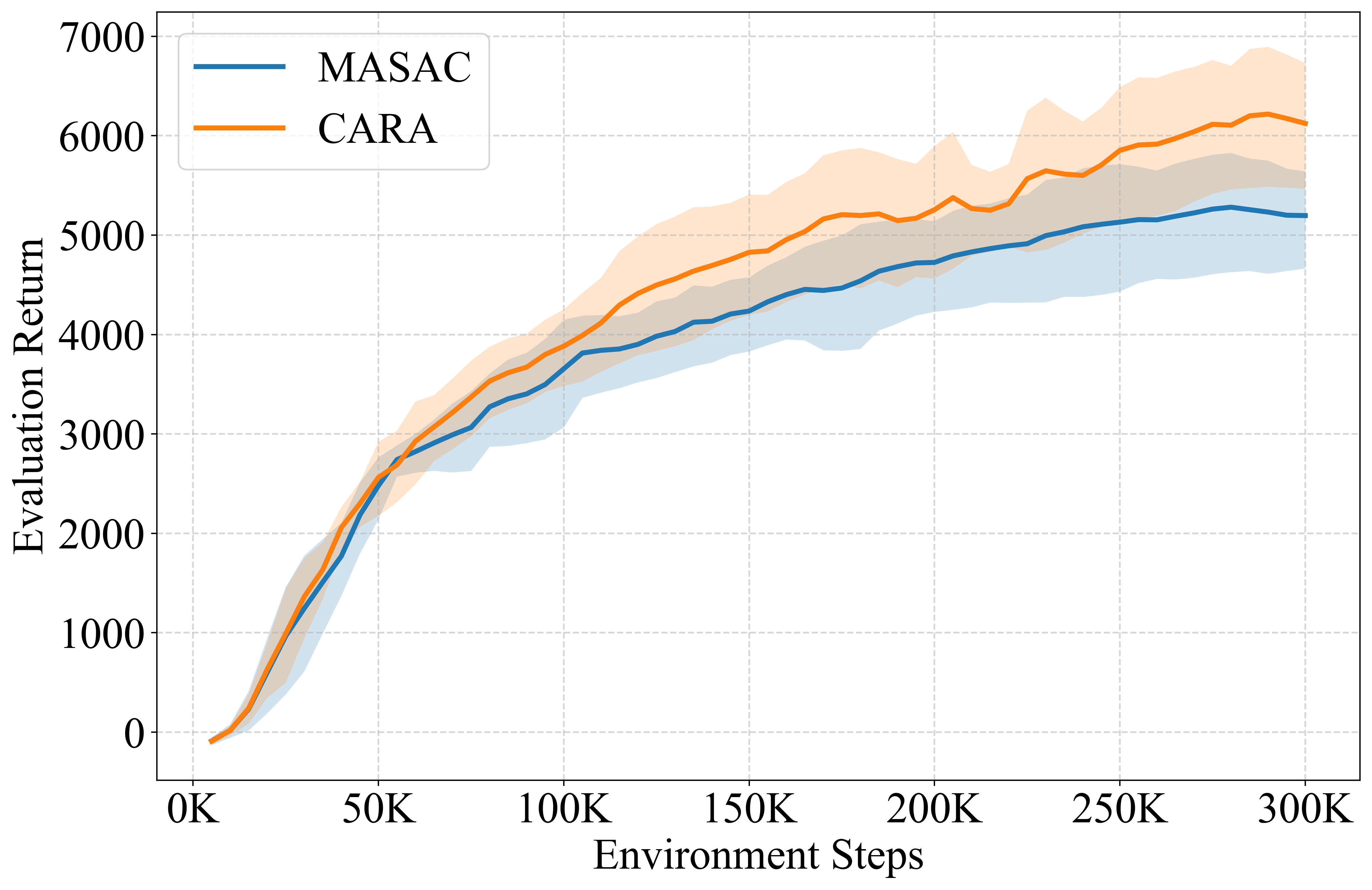}
		\caption{HalfCheetah 6$\times$1}
		\label{fig:ret-hc61}
	\end{subfigure}\hfill
	\begin{subfigure}[t]{0.32\textwidth}
		\centering
		\includegraphics[width=\linewidth]{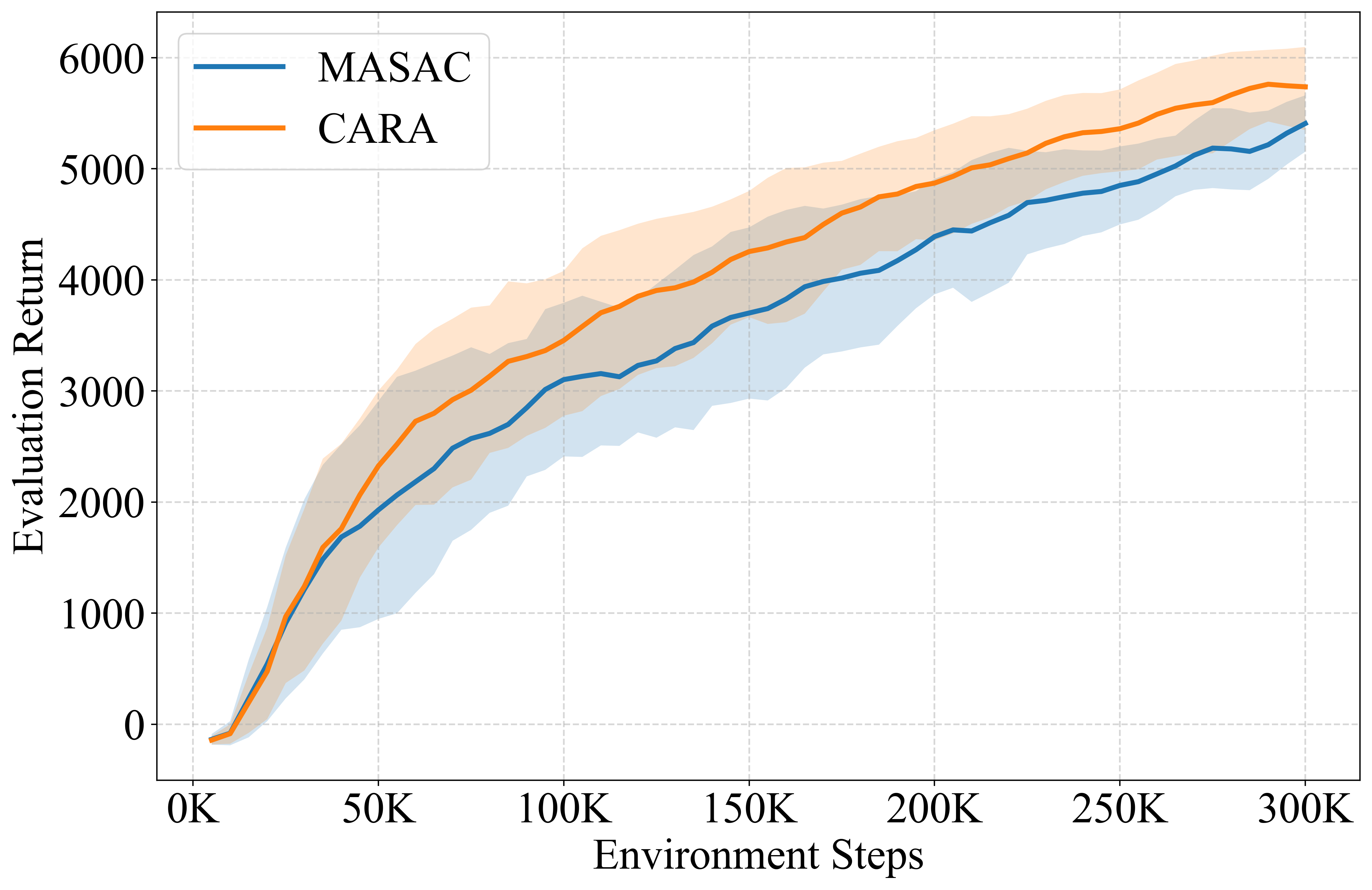}
		\caption{HalfCheetah 2$\times$3}
		\label{fig:ret-hc23}
	\end{subfigure}
	
	\vspace{2mm}
	
	\begin{subfigure}[t]{0.32\textwidth}
		\centering
		\includegraphics[width=\linewidth]{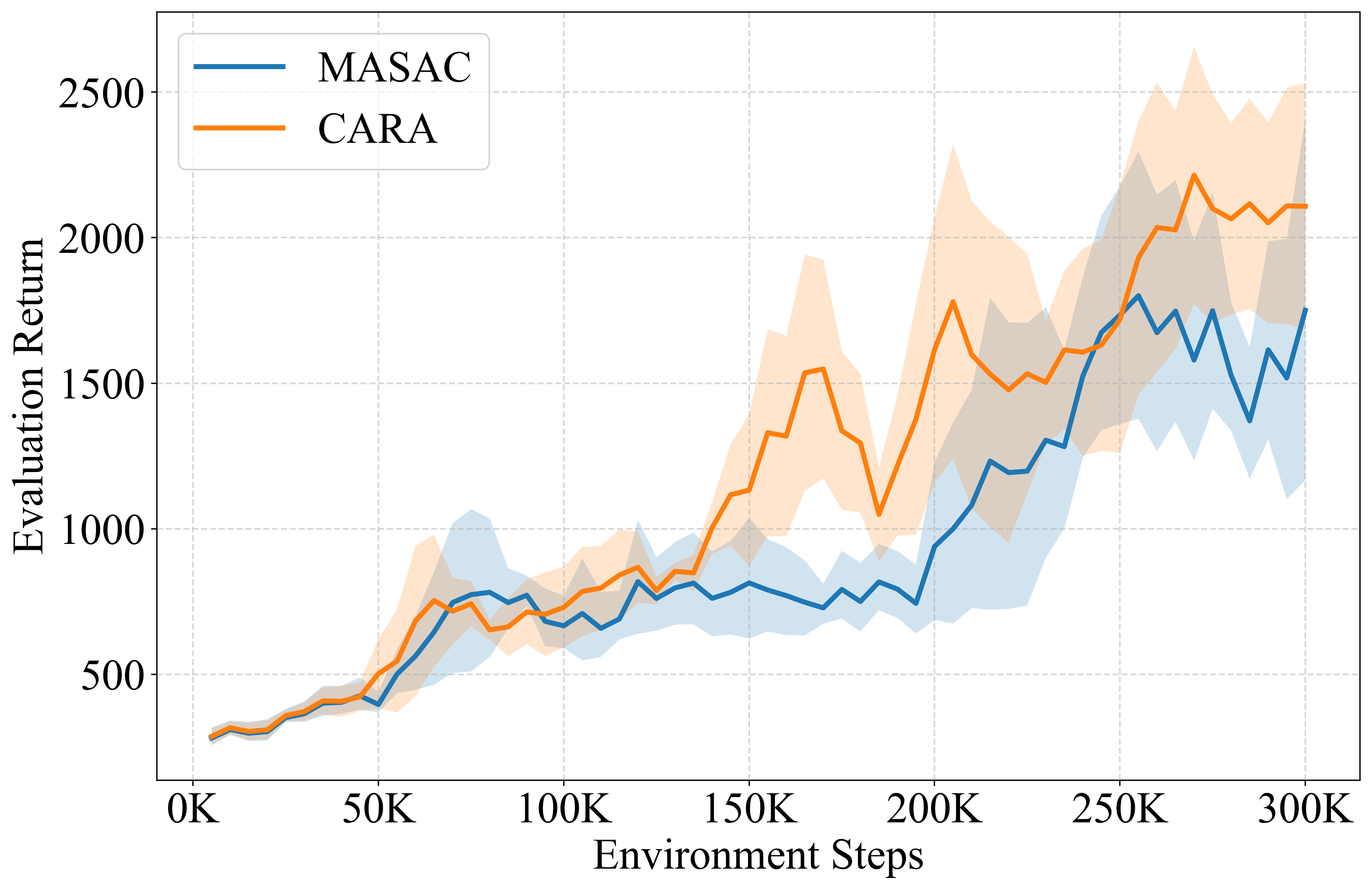}
		\caption{Walker2d 2$\times$3}
		\label{fig:ret-walker}
	\end{subfigure}\hspace{0.02\textwidth}
	\begin{subfigure}[t]{0.32\textwidth}
		\centering
		\includegraphics[width=\linewidth]{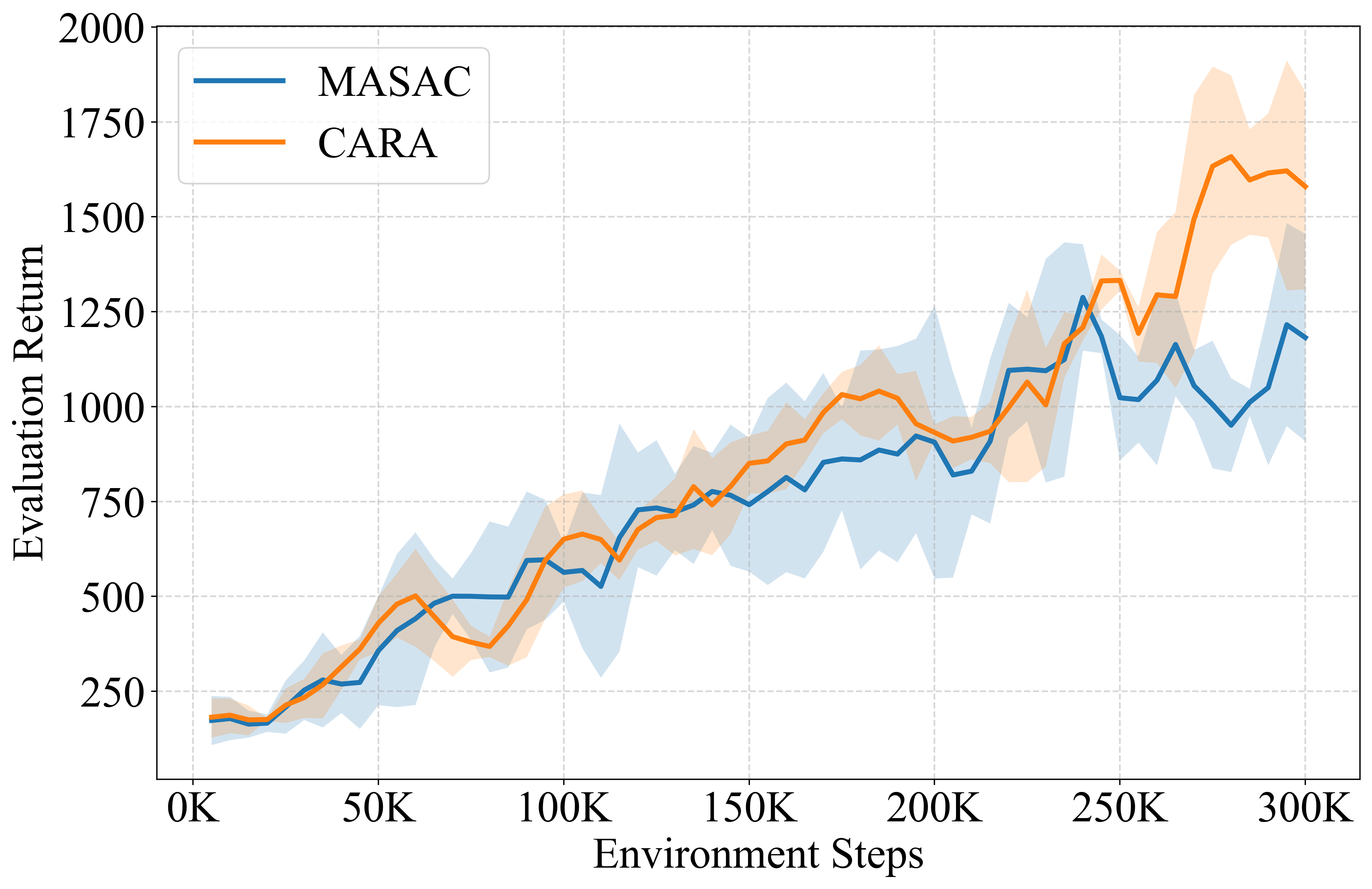}
		\caption{Ant 4$\times$2}
		\label{fig:ret-ant}
	\end{subfigure}
	
	\caption{Evaluation return of MASAC and CARA during training.
		Solid lines show the mean across five seeds and shaded regions
		standard deviation.}
	\Description{Five learning curves comparing MASAC and CARA on
		Hopper 3x1, HalfCheetah 6x1, HalfCheetah 2x3, Walker2d 2x3, and
		Ant 4x2. CARA reaches a higher return than MASAC in every task.}
	\label{fig:returns}
\end{figure*}


\begin{table*}[t]
	\caption{Final return, sample efficiency, and critic fidelity
		(mean $\pm$ standard deviation across seeds). Final return is the
		mean evaluation return over the last 50K steps. Normalized
		AUC is the area under the evaluation curve divided by the total
		number of training steps, which equals the average evaluation
		return over training; higher values mean faster learning. LAF is
		computed on resolved cases and $A_{\mathrm{pair}}$ is the
		within-state pairwise ordering accuracy; both have a chance level
		of $0.5$. Better values are in bold.}
	\label{tab:main-results}
	\centering
	\small
	\setlength{\tabcolsep}{3pt}
	\begin{tabular}{llcccc}
		\toprule
		Task & Method & Final return & Norm.\ AUC & LAF (res.) & $A_{\mathrm{pair}}$\\
		\midrule
		\multirow{2}{*}{Hopper 3$\times$1}
		& MASAC & $1451.02\pm312.69$ & $977.38\pm54.19$ & $0.510\pm0.006$ & $0.490\pm0.001$\\
		& CARA  & $\mathbf{1977.98\pm296.32}$ & $\mathbf{1231.73\pm29.50}$ & $\mathbf{0.644\pm0.002}$ & $\mathbf{0.640\pm0.003}$\\
		\midrule
		\multirow{2}{*}{HalfCheetah 6$\times$1}
		& MASAC & $5372.62\pm488.15$ & $3969.67\pm380.75$ & $0.485\pm0.004$ & $0.505\pm0.003$\\
		& CARA  & $\mathbf{6072.54\pm820.00}$ & $\mathbf{4382.33\pm577.65}$ & $\mathbf{0.562\pm0.004}$ & $\mathbf{0.582\pm0.004}$\\
		\midrule
		\multirow{2}{*}{HalfCheetah 2$\times$3}
		& MASAC & $5409.92\pm308.65$ & $3648.88\pm533.61$ & $0.495\pm0.005$ & $0.510\pm0.003$\\
		& CARA  & $\mathbf{5625.24\pm611.43}$ & $\mathbf{3991.24\pm611.30}$ & $\mathbf{0.591\pm0.003}$ & $\mathbf{0.610\pm0.004}$\\
		\midrule
		\multirow{2}{*}{Walker2d 2$\times$3}
		& MASAC & $1659.57\pm577.42$ & $954.49\pm191.82$ & $0.521\pm0.005$ & $0.481\pm0.006$\\
		& CARA  & $\mathbf{2066.68\pm671.92}$ & $\mathbf{1180.49\pm257.94}$ & $\mathbf{0.552\pm0.004}$ & $\mathbf{0.542\pm0.004}$\\
		\midrule
		\multirow{2}{*}{Ant 4$\times$2}
		& MASAC & $1125.94\pm105.71$ & $772.01\pm95.47$ & $0.457\pm0.008$ & $0.492\pm0.014$\\
		& CARA  & $\mathbf{1486.89\pm256.33}$ & $\mathbf{844.08\pm64.95}$ & $\mathbf{0.550\pm0.012}$ & $\mathbf{0.570\pm0.013}$\\
		\bottomrule
	\end{tabular}
\end{table*}
Once the horizon is calibrated, the CARA term is added on only one
critic update in every $P$; all other updates use the TD loss
alone. Because $P$ is large relative to the critic update rate,
only a small fraction $1/P$ of updates carries the regularizer,
which keeps both its influence on training and the cost of the
extra rollouts low. The joint action that serves as the anchor is the same sample the base learner draws for its next actor update, so the critic is regularized exactly where the actor will query it. All counterfactual rollouts run in a separate simulator instance. Their transitions never enter the replay buffer, and
their simulator steps are counted apart from the training
interactions. The complete algorithm is in Appendix~\ref{app:algorithm}.

\section{Experiments and Results}
\label{sec:results}

This section presents the results of training with CARA. We
compare three things: the return reached by the learned
policies, how quickly that return is reached, and the local
action fidelity of the final critics. We use five most challenging MaMuJoCo tasks: Hopper 3x1, HalfCheetah 6x1 and 2x3, Walker2d 2x3, and Ant 4x2. In the main paper, we present the results for MASAC to match the page limit. CARA is built on top of MASAC, and everything else in the learner stays the same. The results of comparison between MATD3 and its CARA version are reported in Appendix~\ref{app:matd3}.

Each run lasts $300$K environment steps, and both methods share
the same network sizes, optimizer, and update schedule. The
policies are evaluated every $5$K steps, and we report the mean
and standard deviation across seeds. CARA uses the same settings
in every task: $\delta=0.05$, $r_g=0.05$, $N_a=8$ anchors from a mini-batch of 128, per CARA
update, and one CARA update every $P=10$ critic updates. The
rollout horizon is picked once at the end of warm-up. Its
rollouts use extra simulator steps outside the $300$K budget.
The full list of hyperparameters is given in Table~\ref{tab:hparams} (Appendix~\ref{app:algorithm}).

The reward curves are shown in Fig.~\ref{fig:returns}. Across the five tasks, CARA raises the final return over MASAC by
$22.0\%$ on average and the normalized AUC by $15.8\%$
(Table~\ref{tab:main-results}). The gain in AUC shows that CARA
does not only end higher but also learns faster throughout
training, with the largest improvements on Hopper 3$\times$1. MASAC stays close to the chance level of $0.5$ on both fidelity
measures, whereas CARA moves clearly above it. On average over the
five tasks, LAF on resolved cases goes from $0.494$ to $0.580$, a
gain of $8.6$ points, and $A_{\mathrm{pair}}$ goes from $0.496$ to
$0.589$, a gain of $9.3$ points. Walker2d 2$\times$3 shows the smallest gain in terms of fidelity. Here, LAF is calculated after the training ended (on the final model). CARA touches only a
small part of training: it uses $8$ anchors on every tenth update,
which is about $0.6\%$ of the samples the TD loss sees. In
Walker2d, the walker often falls during a branch, and this makes
the branch returns noisy, so more anchors can fail the consistency
test. The targets that remain are shared across six action
coordinates and across gaits that differ from seed to seed. The
critic therefore receives too few aligned signals to change much. This is the limitation that we will address in future work.

\paragraph{Computational cost.}
For $T$ training environment steps and minibatch size $B$,
the total cost of CARA is
\[
\mathcal O\!\left(
T(c_{\mathrm{env}}+Bc_{\mathrm{net}})
+
\frac{T_{\mathrm{post}}}{P}
\left[2KN_ah\,c_{\mathrm{env}}+Bc_{\mathrm{net}}\right]
+
C_{\mathrm{cal}}
\right),
\]
where $T_{\mathrm{post}}=\max\{T-T_w,0\}$ counts steps after
warm-up, $T_w$ refers to the total number of warm-up steps, $c_{\mathrm{env}}$ is the cost of a simulator step
with actor inference, $T_w$ is warm-up stage timestep, $c_{\mathrm{net}}$ is the per-sample
network computation cost, and $C_{\mathrm{cal}}$ is the
one-time calibration cost. With fixed settings, CARA retains
linear scaling in $T$. In our measured configuration, using
one numerical thread per run, MASAC took approximately
$4$ hours and CARA took $5.5$--$6.5$ hours, corresponding
to a $38$--$62.5\%$ increase. This varies with the selected horizon. The detailed cost analysis is provided in Appendix~\ref{app:algorithm}.

\subsection{Limitation and Future Work}

\textbf{Sparse counterfactual coverage:} CARA provides direct alignment targets for at most $8$ of
the $128$ samples in a minibatch, once every $10$ critic
updates. Boundary checks and consistency filtering further
reduce the retained anchors, and each anchor probes only one
action coordinate. This limits rollout cost but leaves much
of the state--action space without direct counterfactual
guidance. The regularizer's effect on these unprobed regions
depends on generalization through the shared critic
parameters, which may vary across tasks and training seeds.

\textbf{Computational cost and simulator access:} CARA can only be
used when the simulator state can be saved and restored, because both
branches of a paired rollout must start from the same stored state.
MaMuJoCo and most physics simulators allow this, but a real system or
a simulator without mid-episode resets does not. The counterfactual
rollouts are also extra simulator steps that never enter the replay
buffer. One CARA update uses at most $2KN_ah$ such steps, which is
$32h$ for our settings, and the horizon calibration is run once on
top of this. As a result, CARA took $38$--$62.5\%$ more wall-clock
time than MASAC in our runs (Section~\ref{sec:results}). Longer
horizons and more anchors increase this cost further, so the anchor
budget is a trade-off between fidelity gains and compute.

Future work will examine how the anchor budget and update
frequency affect fidelity and policy performance, including
whether a fixed rollout budget can be allocated more
effectively across states, agents, and action coordinates.
Our diagnosis and the results with CARA also raise a broader
question for centralized critics in MARL: \textbf{can their inputs
be designed to make the local effects of joint actions easier
to learn and retain?} Our intervention experiments showed
that locally return-improving directions exist, yet critic
gradients often fail to identify them. This finding motivated
CARA, which produced AUC and return gains in several evaluated
settings despite providing only sparse counterfactual
guidance. These results encourage further investigation of
how centralized critics represent action effects. We plan
to explore input representations that support more reliable
local action responses and investigate whether they lead to
more consistent improvements in fidelity and policy
performance across tasks and training seeds.

\section{Conclusion}
The main purpose of this paper was to analyze the LAF of centralized action-value critics and whether there is a direction that improves the LAF as well as the performance. We examined whether centralized critics can distinguish the
consequences of nearby joint actions in cooperative continuous
control. In our MASAC experiments, strong global agreement
between critic values and returns did not translate into
reliable local action responses. Much of this agreement came
from differences between contexts. Within a fixed context,
teammate-action ordering and gradient-sign accuracy remained
close to $50\%$ on average, even though paired rollouts
identified nearby actions that improved return. CARA addresses this gap by aligning the critic's response to
small action changes with counterfactual return estimates.
It applies this regularization at a small set of anchors and
controls its gradient magnitude relative to the TD gradient.
Across five MaMuJoCo tasks, CARA improves MASAC's final return
by $22.0\%$ and normalized AUC by $15.8\%$ on average, alongside
gains of $8.6$ percentage points in LAF and $9.3$ percentage
points in $A_{\mathrm{pair}}$. These improvements incur $38$--$62.5\%$ additional wall-clock time, while computational
cost remains linear in the number of training steps. The benefits are not uniform across tasks and seeds, and the
modest average fidelity gain on Walker2d highlights the need
for more consistent improvements. Sparse counterfactual
coverage also remains a limitation along with the extra simulation steps and cost to implement CARA. Together, these findings
raise a broader question: how should a centralized action-value critic's
inputs and training objective be designed so that it learns
both the value of a situation and the local consequences of
each agent's actions?

\section*{Acknowledgements}
Manas Shil gratefully acknowledges the support of the Prime Minister's Research Fellowship (PMRF), Ministry of Education, Government of India.

\bibliographystyle{plainnat}
\bibliography{references}

@article{monroc2024wfcrl,
	title={{WFCRL}: A multi-agent reinforcement learning benchmark for wind farm control},
	author={Monroc, Claire B and Bu{\v{s}}i{\'c}, Ana and Dubuc, Donatien and Zhu, Jiamin},
	journal={Advances in Neural Information Processing Systems},
	volume={37},
	pages={133254--133281},
	year={2024}
}

@article{gao2024coohoi,
	title={{CooHOI}: Learning cooperative human-object interaction with manipulated object dynamics},
	author={Gao, Jiawei and Wang, Ziqin and Xiao, Zeqi and Wang, Jingbo and Wang, Tai and Cao, Jinkun and Hu, Xiaolin and Liu, Si and Dai, Jifeng and Pang, Jiangmiao},
	journal={Advances in Neural Information Processing Systems},
	volume={37},
	pages={79741--79763},
	year={2024}
}

@inproceedings{chen2022bidexhands,
	title     = {Towards Human-Level Bimanual Dexterous Manipulation with Reinforcement Learning},
	author    = {Chen, Yuanpei and Wu, Tianhao and Wang, Shengjie and Feng, Xidong and Jiang, Jiechuan and Lu, Zongqing and McAleer, Stephen and Dong, Hao and Zhu, Song-Chun and Yang, Yaodong},
	booktitle = {Advances in Neural Information Processing Systems (Datasets and Benchmarks Track)},
	volume    = {35},
	year      = {2022}
}

@article{oliehoek2008optimal,
	title   = {Optimal and Approximate {Q}-Value Functions for Decentralized {POMDPs}},
	author  = {Oliehoek, Frans A. and Spaan, Matthijs T. J. and Vlassis, Nikos},
	journal = {Journal of Artificial Intelligence Research},
	volume  = {32},
	pages   = {289--353},
	year    = {2008},
	doi     = {10.1613/jair.2447}
}

@inproceedings{lowe2017multi,
	title     = {Multi-Agent Actor-Critic for Mixed Cooperative-Competitive Environments},
	author    = {Lowe, Ryan and Wu, Yi and Tamar, Aviv and Harb, Jean
	and Abbeel, Pieter and Mordatch, Igor},
	booktitle = {Advances in Neural Information Processing Systems},
	volume    = {30},
	pages     = {6379--6390},
	year      = {2017},
	url       = {https://proceedings.neurips.cc/paper/2017/hash/68a9750337a418a86fe06c1991a1d64c-Abstract.html}
}

@inproceedings{foerster2018counterfactual,
	title={Counterfactual multi-agent policy gradients},
	author={Foerster, Jakob and Farquhar, Gregory and Afouras, Triantafyllos and Nardelli, Nantas and Whiteson, Shimon},
	booktitle={Proceedings of the AAAI conference on artificial intelligence},
	volume={32},
	number={1},
	year={2018}
}

@article{ackermann2019reducing,
	title   = {Reducing Overestimation Bias in Multi-Agent Domains Using Double Centralized Critics},
	author  = {Ackermann, Johannes and Gabler, Volker and Osa, Takayuki
	and Sugiyama, Masashi},
	journal = {arXiv preprint arXiv:1910.01465},
	year    = {2019},
	url     = {https://arxiv.org/abs/1910.01465}
}

@inproceedings{peng2021facmac,
	title     = {{FACMAC}: Factored Multi-Agent Centralised Policy Gradients},
	author    = {Peng, Bei and Rashid, Tabish and Schroeder de Witt, Christian
	and Kamienny, Pierre-Alexandre and Torr, Philip
	and B{\"o}hmer, Wendelin and Whiteson, Shimon},
	booktitle = {Advances in Neural Information Processing Systems},
	volume    = {34},
	pages     = {12208--12221},
	year      = {2021},
	url       = {https://proceedings.neurips.cc/paper/2021/hash/65b9eea6e1cc6bb9f0cd2a47751a186f-Abstract.html}
}

@inproceedings{haarnoja2018soft,
	title     = {Soft Actor-Critic: Off-Policy Maximum Entropy Deep Reinforcement Learning with a Stochastic Actor},
	author    = {Haarnoja, Tuomas and Zhou, Aurick and Abbeel, Pieter and Levine, Sergey},
	booktitle = {Proceedings of the 35th International Conference on Machine Learning},
	series    = {Proceedings of Machine Learning Research},
	volume    = {80},
	pages     = {1861--1870},
	year      = {2018}
}

@article{bettini2024benchmarl,
	title   = {{BenchMARL}: Benchmarking Multi-Agent Reinforcement Learning},
	author  = {Bettini, Matteo and Prorok, Amanda and Moens, Vincent},
	journal = {Journal of Machine Learning Research},
	volume  = {25},
	number  = {217},
	pages   = {1--10},
	year    = {2024}
}

@inproceedings{lyu2021contrasting,
	title     = {Contrasting Centralized and Decentralized Critics in Multi-Agent Reinforcement Learning},
	author    = {Lyu, Xueguang and Xiao, Yuchen and Daley, Brett and Amato, Christopher},
	booktitle = {Proceedings of the 20th International Conference on Autonomous Agents and MultiAgent Systems (AAMAS)},
	pages     = {844--852},
	year      = {2021}
}

@article{lyu2023centralized,
	title   = {On Centralized Critics in Multi-Agent Reinforcement Learning},
	author  = {Lyu, Xueguang and Baisero, Andrea and Xiao, Yuchen and Daley, Brett and Amato, Christopher},
	journal = {Journal of Artificial Intelligence Research},
	volume  = {77},
	pages   = {295--354},
	year    = {2023},
	doi     = {10.1613/jair.1.14386}
}

@inproceedings{fujimoto2022trust,
	title     = {Why Should {I} Trust You, {B}ellman? {T}he {B}ellman Error is a Poor Replacement for Value Error},
	author    = {Fujimoto, Scott and Meger, David and Precup, Doina and Nachum, Ofir and Gu, Shixiang Shane},
	booktitle = {Proceedings of the 39th International Conference on Machine Learning},
	series    = {Proceedings of Machine Learning Research},
	volume    = {162},
	pages     = {6918--6943},
	year      = {2022}
}

@inproceedings{ilyas2020closer,
	title     = {A Closer Look at Deep Policy Gradients},
	author    = {Ilyas, Andrew and Engstrom, Logan and Santurkar, Shibani and Tsipras, Dimitris and Janoos, Firdaus and Rudolph, Larry and Madry, Aleksander},
	booktitle = {International Conference on Learning Representations},
	year      = {2020}
}

@inproceedings{doro2020mage,
	title     = {How to Learn a Useful Critic? {M}odel-based Action-Gradient-Estimator Policy Optimization},
	author    = {D'Oro, Pierluca and Ja{\'s}kowski, Wojciech},
	booktitle = {Advances in Neural Information Processing Systems},
	volume    = {33},
	pages     = {313--324},
	year      = {2020}
}

@inproceedings{wang2026continuous,
	title     = {Continuous-Time Value Iteration for Multi-Agent Reinforcement Learning},
	author    = {Wang, Xuefeng and Zhang, Lei and Pu, Henglin and Qureshi, Ahmed H. and Li, Husheng},
	booktitle = {International Conference on Learning Representations},
	year      = {2026}
	}

@inproceedings{fujimoto2018addressing,
	title     = {Addressing Function Approximation Error in Actor-Critic Methods},
	author    = {Fujimoto, Scott and van Hoof, Herke and Meger, David},
	booktitle = {Proceedings of the 35th International Conference on Machine Learning},
	series    = {Proceedings of Machine Learning Research},
	volume    = {80},
	pages     = {1587--1596},
	year      = {2018}
}

@article{kraemer2016multi,
	title   = {Multi-Agent Reinforcement Learning as a Rehearsal for Decentralized Planning},
	author  = {Kraemer, Landon and Banerjee, Bikramjit},
	journal = {Neurocomputing},
	volume  = {190},
	pages   = {82--94},
	year    = {2016}
}

@inproceedings{silver2014deterministic,
	title     = {Deterministic Policy Gradient Algorithms},
	author    = {Silver, David and Lever, Guy and Heess, Nicolas and Degris, Thomas and Wierstra, Daan and Riedmiller, Martin},
	booktitle = {Proceedings of the 31st International Conference on Machine Learning},
	series    = {Proceedings of Machine Learning Research},
	volume    = {32},
	number    = {1},
	pages     = {387--395},
	year      = {2014}
}

@inproceedings{kuba2021settling,
	title     = {Settling the Variance of Multi-Agent Policy Gradients},
	author    = {Kuba, Jakub Grudzien and Wen, Muning and Meng, Linghui and Gu, Shangding and Zhang, Haifeng and Mguni, David Henry and Wang, Jun and Yang, Yaodong},
	booktitle = {Advances in Neural Information Processing Systems},
	volume    = {34},
	year      = {2021}
}

@inproceedings{jafferjee2025taming,
	title     = {Taming Multi-Agent Reinforcement Learning with Estimator Variance Reduction},
	author    = {Jafferjee, Taher and Ziomek, Juliusz and Yang, Tianpei and Dai, Zipeng and Wang, Jianhong and Taylor, Matthew E. and Shao, Kun and Wang, Jun and Mguni, David},
	booktitle = {Proceedings of the 24th International Conference on Autonomous Agents and Multiagent Systems (AAMAS)},
	year      = {2025}
}

@inproceedings{littman1994markov,
	title     = {Markov Games as a Framework for Multi-Agent Reinforcement Learning},
	author    = {Littman, Michael L.},
	booktitle = {Proceedings of the Eleventh International Conference on Machine Learning},
	pages     = {157--163},
	year      = {1994}
}

@article{robinson1950ecological,
	title   = {Ecological Correlations and the Behavior of Individuals},
	author  = {Robinson, W. S.},
	journal = {American Sociological Review},
	volume  = {15},
	number  = {3},
	pages   = {351--357},
	year    = {1950}
}

@inproceedings{kuba2022trust,
	title     = {Trust Region Policy Optimisation in Multi-Agent Reinforcement Learning},
	author    = {Kuba, Jakub Grudzien and Chen, Ruiqing and Wen, Muning and Wen, Ying and Sun, Fanglei and Wang, Jun and Yang, Yaodong},
	booktitle = {International Conference on Learning Representations (ICLR)},
	year      = {2022}
}

\clearpage
\onecolumn
\appendix

\section{Proof of Proposition~\ref*{prop:decomp}}
\label{app:proof-decomp}

\paragraph{Setting.}
We use the notation of Section~\ref{sec:prelim}. A probe
context $c\in\{1,\ldots,C\}$ fixes a state, a focal agent, and
that agent's action, and each context holds $M$ teammate-action
realizations. $Q_{cm}$ and $\widehat G_{cm}$ are the critic value
and the empirical return of realization $m$ in context $c$, and
\begin{equation*}
\bar Q_c=\frac{1}{M}\sum_{m=1}^{M}Q_{cm},
\qquad
\bar G_c=\frac{1}{M}\sum_{m=1}^{M}\widehat G_{cm}
\end{equation*}
are the context means. $\rho_{\mathrm{pooled}}^{P}$ is the
Pearson correlation between $Q_{cm}$ and $\widehat G_{cm}$,
$\rho_{\mathrm{between}}^{P}$ the Pearson correlation between
$\bar Q_c$ and $\bar G_c$, and $\rho_{\mathrm{within}}^{P}$ the
Pearson correlation between the centered values $Q_{cm}-\bar Q_c$
and $\widehat G_{cm}-\bar G_c$. The between-context variance
shares are
\begin{equation*}
\eta_Q=
\frac{\operatorname{Var}_c(\bar Q_c)}
{\operatorname{Var}_{c,m}(Q_{cm})},
\qquad
\eta_G=
\frac{\operatorname{Var}_c(\bar G_c)}
{\operatorname{Var}_{c,m}(\widehat G_{cm})},
\end{equation*}
with all moments taken under uniform sampling of contexts and
their $M$ realizations.

\begin{propositionrestated}[Decomposition of the pooled correlation]
\label{prop:decomp-app}
Assume that the total, between-context, and within-context
variances are positive. Then
\begin{equation}
\rho_{\mathrm{pooled}}^{P}
=
\sqrt{\eta_Q\eta_G}\,\rho_{\mathrm{between}}^{P}
+
\sqrt{(1-\eta_Q)(1-\eta_G)}\,\rho_{\mathrm{within}}^{P}.
\end{equation}
Since $|\rho_{\mathrm{within}}^{P}|\le 1$, it follows that
\begin{equation}
\bigl|\rho_{\mathrm{pooled}}^{P}
-\sqrt{\eta_Q\eta_G}\,\rho_{\mathrm{between}}^{P}\bigr|
\le\sqrt{(1-\eta_Q)(1-\eta_G)}.
\end{equation}
\end{propositionrestated}

\begin{proof}
\textit{Step 1: a random-variable view.}
Draw a context $c$ uniformly from $\{1,\ldots,C\}$ and a
realization $m$ uniformly from $\{1,\ldots,M\}$, and set
\begin{equation*}
Q=Q_{cm},\qquad G=\widehat G_{cm},\qquad
B_Q=\bar Q_c,\qquad B_G=\bar G_c,
\end{equation*}
with within-context residuals
\begin{equation*}
W_Q=Q-B_Q,\qquad W_G=G-B_G.
\end{equation*}
Every expectation, variance, and covariance below is taken under
this uniform distribution. Because each context carries the same
weight, the moments of $B_Q$ and $B_G$ coincide with those of the
context means taken over $c$ alone.

\textit{Step 2: the residuals have zero conditional mean.}
By the definition of the context means,
\begin{equation*}
\mathbb E[Q\mid c]=B_Q,
\qquad
\mathbb E[G\mid c]=B_G,
\end{equation*}
and therefore
\begin{equation*}
\mathbb E[W_Q\mid c]=\mathbb E[W_G\mid c]=0 .
\end{equation*}
In particular, $\mathbb E[W_Q]=\mathbb E[W_G]=0$.

\textit{Step 3: between and within parts are uncorrelated.}
$B_Q$ depends on the context only, so conditioning on $c$ gives
\begin{align*}
\operatorname{Cov}(B_Q,W_G)
&=\mathbb E\bigl[(B_Q-\mathbb E[B_Q])\,W_G\bigr]\\
&=\mathbb E\bigl[(B_Q-\mathbb E[B_Q])\,
\mathbb E[W_G\mid c]\bigr]
=0 .
\end{align*}
The same argument shows
\begin{equation*}
\operatorname{Cov}(W_Q,B_G)
=\operatorname{Cov}(B_Q,W_Q)
=\operatorname{Cov}(B_G,W_G)
=0 .
\end{equation*}

\textit{Step 4: splitting covariance and variances.}
Writing $Q=B_Q+W_Q$ and $G=B_G+W_G$ and using Step~3,
\begin{equation*}
\operatorname{Cov}(Q,G)
=\operatorname{Cov}(B_Q,B_G)+\operatorname{Cov}(W_Q,W_G),
\end{equation*}
and, in the same way,
\begin{align*}
\operatorname{Var}(Q)&=\operatorname{Var}(B_Q)+\operatorname{Var}(W_Q),\\
\operatorname{Var}(G)&=\operatorname{Var}(B_G)+\operatorname{Var}(W_G).
\end{align*}
By the definitions of $\eta_Q$ and $\eta_G$, these become
\begin{align*}
\operatorname{Var}(B_Q)&=\eta_Q\operatorname{Var}(Q),&
\operatorname{Var}(W_Q)&=(1-\eta_Q)\operatorname{Var}(Q),\\
\operatorname{Var}(B_G)&=\eta_G\operatorname{Var}(G),&
\operatorname{Var}(W_G)&=(1-\eta_G)\operatorname{Var}(G).
\end{align*}

\textit{Step 5: rewriting each covariance as a correlation.}
By the definitions of the between-context and within-context
Pearson correlations,
\begin{align*}
\operatorname{Cov}(B_Q,B_G)
&=\rho_{\mathrm{between}}^{P}
\sqrt{\operatorname{Var}(B_Q)\operatorname{Var}(B_G)},\\
\operatorname{Cov}(W_Q,W_G)
&=\rho_{\mathrm{within}}^{P}
\sqrt{\operatorname{Var}(W_Q)\operatorname{Var}(W_G)}.
\end{align*}

\textit{Step 6: the identity.}
Substituting Step~5 into the covariance split of Step~4,
dividing by $\sqrt{\operatorname{Var}(Q)\operatorname{Var}(G)}$,
and using the variance shares gives
\begin{equation*}
\rho_{\mathrm{pooled}}^{P}
=\sqrt{\eta_Q\eta_G}\,\rho_{\mathrm{between}}^{P}
+\sqrt{(1-\eta_Q)(1-\eta_G)}\,\rho_{\mathrm{within}}^{P}.
\end{equation*}

\textit{Step 7: the bound.}
Moving the first term to the left and using
$|\rho_{\mathrm{within}}^{P}|\le 1$,
\begin{align*}
\bigl|\rho_{\mathrm{pooled}}^{P}
-\sqrt{\eta_Q\eta_G}\,\rho_{\mathrm{between}}^{P}\bigr|
&=\sqrt{(1-\eta_Q)(1-\eta_G)}\,|\rho_{\mathrm{within}}^{P}|\\
&\le\sqrt{(1-\eta_Q)(1-\eta_G)} ,
\end{align*}
which proves both claims.
\end{proof}

\begin{remark}
Spearman's coefficient is the Pearson correlation of ranks. The
same identity therefore holds for the Spearman versions of the
three correlations once $Q_{cm}$ and $\widehat G_{cm}$ are
replaced by their pooled ranks, with $\eta_Q$ and $\eta_G$
computed on those ranks. The decomposition itself is classical
in the analysis of ecological
correlations~\cite{robinson1950ecological}.
\end{remark}
\section{Diagnosis Results}
\label{app:diagnosis}

Table~\ref{tab:diagnosis} and Table~\ref{tab:diagnosis-matd3} summarizes the diagnosis reported in
Section~\ref{sec:diagnosis}. Metrics are averaged over checkpoints within each
seed; entries give the mean and standard deviation across 10 seeds. 

\begin{table}[h]
	\caption{Summary of the diagnosis of Section~\ref{sec:diagnosis} for MASAC (mean
		$\pm$ standard deviation across seeds). The chance level is $0.5$
		for ordering accuracy, LAF, and improvement rates.}
	\label{tab:diagnosis}
	\centering
	\small
	\setlength{\tabcolsep}{3pt}
	\begin{tabular}{lcccccc}
		\toprule
		Metric & Hopper 3x1 & HalfCheetah 6x1 & HalfCheetah 2x3
		& Ant 4x2 & Walker2d 2x3 & MultiWalker\\
		\midrule
		\textit{Global agreement} & & & & & &\\
		$\rho_S$ & $0.622\pm0.070$ & $0.631\pm0.050$ & $0.773\pm0.014$ & $0.675\pm0.004$
		& $0.661\pm0.131$ & $0.617\pm0.061$\\
		$\rho_P$ & $0.757\pm0.025$ & $0.794\pm0.060$ & $0.879\pm0.008$ & $0.680\pm0.010$
		& $0.723\pm0.081$ & $0.748\pm0.032$\\
		\midrule
		\textit{Action ordering} & & & & & &\\
		$A_{\mathrm{pair}}$ & $0.498\pm0.007$ & $0.511\pm0.008$ & $0.475\pm0.004$
		& $0.536\pm0.036$ & $0.491\pm0.012$ & $0.506\pm0.010$\\
		\midrule
		\textit{Local fidelity} & & & & & &\\
		LAF, all cases & $0.501\pm0.007$ & $0.505\pm0.005$ &$0.475\pm0.020$
		& $0.488\pm0.032$ & $0.486\pm0.025$ & $0.499\pm0.012$\\
		LAF, resolved & $0.502\pm0.037$ & $0.504\pm0.045$ & $0.485\pm0.004$
		& $0.490\pm0.043$ & $0.446\pm0.012$ & $0.501\pm0.031$\\
		Fraction resolved & $0.184\pm0.024$ & $0.048\pm0.006$ & $0.275\pm0.002$
		& $0.683\pm0.044$ & $0.211\pm0.045$ & $0.192\pm0.027$\\
		\midrule
		\textit{Improvement rate} & & & & & &\\
		Critic direction & $0.497\pm0.010$ & $0.483\pm0.013$ & $0.445\pm0.020$
		& $0.434\pm0.036$ & $0.477\pm0.014$ & $0.494\pm0.012$\\
		Random direction & $0.503\pm0.005$ & $0.493\pm0.005$ & $0.435\pm0.030$
		& $0.441\pm0.019$ & $0.499\pm0.005$ & $0.501\pm0.007$\\
		Empirical direction & $0.690\pm0.018$ & $0.620\pm0.018$ & $0.815\pm0.002$
		& $0.814\pm0.017$ & $0.642\pm0.044$ & $0.618\pm0.020$\\
		Empirical, resolved & $0.859\pm0.021$ & $0.659\pm0.021$ & $0.745\pm0.004$
		& $0.937\pm0.015$ & $0.891\pm0.033$ & $0.847\pm0.025$\\
		\bottomrule
	\end{tabular}
\end{table}

\begin{table}[!h]
	\caption{Summary of the diagnosis of Section~\ref{sec:diagnosis} for MATD3 (mean
		$\pm$ standard deviation across seeds). The chance level is $0.5$
		for ordering accuracy, LAF, and improvement rates. MATD3 rollouts
		are deterministic, so there is no resolved subset; the improvement
		rates come from the cross-radius test, in which the empirical
		direction is found at $\delta=0.05$ and evaluated at $\delta=0.02$.}
	\label{tab:diagnosis-matd3}
	\centering
	\small
	\setlength{\tabcolsep}{3pt}
	\begin{tabular}{lcccccc}
		\toprule
		Metric & Hopper 3x1 & HalfCheetah 6x1 & HalfCheetah 2x3
		& Ant 4x2 & Walker2d 2x3 & MultiWalker\\
		\midrule
		\textit{Global agreement} & & & & & & \\
		$\rho_S$ & $0.682\pm0.090$ & $0.652\pm0.050$ & $0.753\pm0.013$ & $0.723\pm0.013$
		& $0.761\pm0.111$ & $0.717\pm0.021$\\
		$\rho_P$ & $0.777\pm0.031$ & $0.792\pm0.060$ & $0.890\pm0.002$ & $0.730\pm0.014$
		& $0.823\pm0.082$ & $0.680\pm0.022$\\
		\midrule
		\textit{Action ordering} & & & & & & \\
		$A_{\mathrm{pair}}$ & $0.485\pm0.008$ & $0.501\pm0.007$ & $0.510\pm0.010$
		& $0.516\pm0.026$ & $0.501\pm0.013$ & $0.496\pm0.009$\\
		\midrule
		\textit{Local fidelity} & & & & & & \\
		LAF, all cases & $0.501\pm0.009$ & $0.480\pm0.010$ & $0.501\pm0.008$
		& $0.478\pm0.022$ & $0.506\pm0.025$ & $0.509\pm0.010$\\
		\midrule
		\textit{Improvement rate} & & & & & & \\
		Critic direction & $0.480\pm0.009$ & $0.505\pm0.004$ & $0.511\pm0.003$
		& $0.445\pm0.040$ & $0.480\pm0.011$ & $0.504\pm0.003$\\
		Random direction & $0.495\pm0.004$ & $0.500\pm0.006$ & $0.500\pm0.005$
		& $0.450\pm0.015$ & $0.490\pm0.006$ & $0.503\pm0.008$\\
		Empirical direction & $0.710\pm0.010$ & $0.640\pm0.008$ & $0.680\pm0.007$
		& $0.740\pm0.016$ & $0.724\pm0.006$ & $0.662\pm0.015$\\
		\bottomrule
	\end{tabular}
\end{table}

\paragraph{Why MATD3 has no resolved cases.}
For MASAC, a case is called resolved when the paired $t$-test on
the $K_{\mathrm{diag}}$ return differences $\Delta_\ell=G_{H,\ell}^{+}-G_{H,\ell}^{-}$
gives $p<0.05$. The test asks whether the measured slope is larger
than the Monte Carlo noise of the rollouts, so it only makes sense
when repeated rollouts can come out differently. With MATD3 they
cannot. Every branch starts from the same restored MuJoCo state,
and the simulator itself is deterministic. After the prescribed
first action, the agents follow their deterministic policies
$\mu_i(o_i)$ with no exploration noise. The reference return uses
rewards only, without a learned bootstrap, so target-policy
smoothing does not enter it either. Each of the $K_{\mathrm{diag}}$ repetitions
therefore reproduces the same trajectory, the same return, and the
same difference $\Delta_\ell$. The sample standard deviation
$s_\Delta$ is zero, and the statistic
$t_\Delta=\bar\Delta\sqrt{K_{\mathrm{diag}}}/s_\Delta$ is either infinite or, when
$\bar\Delta=0$, undefined. In this setting every measured slope is
exact for the policy being evaluated, and a resolved subset would
simply repeat the full set of non-zero cases. We therefore omit the
resolved rows for MATD3. MASAC is different because its policies are stochastic. After the
prescribed first action, each agent samples its next actions from
$\pi_i(\cdot\mid o_i)$, and every repetition draws a fresh noise
sequence; the two branches of one repetition share it, but
different repetitions do not. The $K_{\mathrm{diag}}$ paired differences
$\Delta_\ell$ therefore vary, $s_\Delta$ is positive, and the
$t$-test can tell a slope that stands out from this sampling noise
from one that does not. Resolved cases are those where it does.

Exactness does not mean the slope is reliable. Without rollout
noise, the main risk is that the dynamics are not smooth: a step of
size $\delta$ may cross a contact event, and the sign of the
difference can then depend on the step size. We check this with
the cross-radius test, which finds the empirical direction at
$\delta=0.05$ and evaluates it at $\delta=0.02$, so that a
direction counts only if it holds at both scales. We could have
added noise to the MATD3 rollouts to create resolved cases, but the
reference would then describe a noisy policy rather than the
deterministic one that the MATD3 critic is trained to evaluate.

\section{CARA Targets for Each Base Learner}
\label{app:cara-targets}

Section~\ref{sec:cara_targets} writes the branch return in a
form that applies to any base learner,
\begin{equation*}
G_{h}^{\pm}
=
\sum_{t=0}^{\tau^\pm-1}\gamma^t\widetilde r_t^{\pm}
+
b^{\pm}\gamma^{h}\,\bar U(x_h^{\pm}),
\end{equation*}
where $x_h^{\pm}$ is the centralized critic input reached after
$h$ steps in the corresponding branch. Only the reward
$\widetilde r_t^{\pm}$ and the bootstrap $\bar U$ depend on the
base learner. In both cases the target follows the convention the
base learner already uses for its own Bellman target, so CARA
does not introduce a second notion of value.

\paragraph{MATD3.}
The reward is used as it is, $\widetilde r_t^{\pm}=r_t^{\pm}$ for all
$t$. The bootstrap follows the clipped double-Q target of MATD3: the
target actors propose an action, clipped Gaussian smoothing noise is
added, and the smaller of the two target critics is taken,
\begin{equation*}
	\bar U(x_h^{\pm})
	=
	\min_{k=1,2} Q_{\bar\phi_k}\bigl(x_h^{\pm},\tilde{\mathbf a}_h^{\pm}\bigr),
	\qquad
	\tilde{\mathbf a}_h^{\pm}
	=
	\operatorname{clip}_{\mathcal A}\Bigl(
	\bar{\boldsymbol\mu}(\mathbf o_h^{\pm})
	+\operatorname{clip}(\boldsymbol\epsilon,-c,c)\Bigr),
	\quad
	\boldsymbol\epsilon\sim\mathcal N(0,\tilde\sigma^2 I),
\end{equation*}
where $\mathbf o_h^{\pm}$ are the agents' observations at step $h$,
$\tilde\sigma=0.2$ and $c=0.5$. The two branches of one estimate
share the same draw $\boldsymbol\epsilon$, and each of the $K$
estimates uses a fresh one.

\paragraph{MASAC.}
The bootstrap is the target value network, $\bar U=\bar V$, and
the reward follows the soft convention. The prescribed first
action carries no entropy term, so $\widetilde r_0^{\pm}=r_0^{\pm}$.
From $t\ge1$, when actions are sampled from the current policies,
\begin{equation*}
\widetilde r_t^{\pm}
=
r_t^{\pm}
-\alpha\sum_{k\in\mathcal I}
\log\pi_k\bigl(a_{k,t}^{\pm}\mid o_{k,t}^{\pm}\bigr).
\end{equation*}

\section{Proof of Lemma~\ref*{lem:budget}}
\label{app:proof-budget}

\begin{lemmarestated}[Gradient budget]
\label{lem:budget-app}
Let $\mathbf d=\nabla_\phi\mathcal L_{\mathrm{TD}}\neq\mathbf 0$ and
$\mathbf c=\nabla_\phi\mathcal L_{\mathrm{CARA}}\neq\mathbf 0$, let
$\lambda_u=r_g\|\mathbf d\|_2/\|\mathbf c\|_2$ with $0<r_g<1$, and
let $\mathbf g=\mathbf d+\lambda_u\mathbf c$. Then
\textit{(i)} $\|\lambda_u\mathbf c\|_2=r_g\|\mathbf d\|_2$;
\textit{(ii)} $\mathbf d^{\top}\mathbf g\ge(1-r_g)\|\mathbf d\|_2^2>0$;
\textit{(iii)} the angle $\theta$ between $\mathbf g$ and $\mathbf d$
satisfies $\sin\theta\le r_g$.
\end{lemmarestated}

\begin{proof}
Throughout, write $\mathbf p=\lambda_u\mathbf c$ for the CARA part
of the update, so that $\mathbf g=\mathbf d+\mathbf p$, and let
$D=\|\mathbf d\|_2>0$.

\textit{Part (i).}
Since $\lambda_u>0$,
\begin{equation*}
\|\mathbf p\|_2
=\lambda_u\|\mathbf c\|_2
=r_g\frac{D}{\|\mathbf c\|_2}\,\|\mathbf c\|_2
=r_g D .
\end{equation*}

\textit{Part (ii).}
Expanding the inner product and applying the Cauchy--Schwarz
inequality,
\begin{align*}
\mathbf d^{\top}\mathbf g
&=D^2+\mathbf d^{\top}\mathbf p\\
&\ge D^2-D\,\|\mathbf p\|_2\\
&=(1-r_g)D^2 ,
\end{align*}
where the last line uses part (i). The right-hand side is
positive because $r_g<1$ and $D>0$. In particular
$\mathbf g\neq\mathbf 0$, so the angle in part (iii) is well
defined, and $\theta<\pi/2$.

\textit{Part (iii).}
Split $\mathbf p$ into a component along $\mathbf d$ and a
component orthogonal to it,
\begin{equation*}
\mathbf p=x\,\frac{\mathbf d}{D}+\mathbf p_{\perp},
\qquad
x=\frac{\mathbf d^{\top}\mathbf p}{D},
\qquad
\mathbf d^{\top}\mathbf p_{\perp}=0 .
\end{equation*}
By part (i),
\begin{equation*}
x^2+\|\mathbf p_{\perp}\|_2^2=\|\mathbf p\|_2^2=r_g^2D^2 ,
\end{equation*}
so $|x|\le r_gD$. The combined gradient then has a component
$D+x$ along $\mathbf d$ and the orthogonal component
$\mathbf p_{\perp}$, which gives
\begin{equation*}
\|\mathbf g\|_2^2=(D+x)^2+\|\mathbf p_{\perp}\|_2^2,
\qquad
\sin^2\theta=\frac{\|\mathbf p_{\perp}\|_2^2}{\|\mathbf g\|_2^2}.
\end{equation*}
The claim $\sin\theta\le r_g$ is therefore equivalent to
\begin{equation*}
\|\mathbf p_{\perp}\|_2^2\,(1-r_g^2)\le r_g^2(D+x)^2 .
\end{equation*}
Substituting $\|\mathbf p_{\perp}\|_2^2=r_g^2D^2-x^2$ and
collecting terms, the right-hand side minus the left-hand side
equals
\begin{align*}
&r_g^2(D+x)^2-(r_g^2D^2-x^2)(1-r_g^2)\\
&\quad=x^2+2r_g^2Dx+r_g^4D^2\\
&\quad=(x+r_g^2D)^2\;\ge 0 ,
\end{align*}
which proves $\sin\theta\le r_g$. Since $\theta<\pi/2$ by
part (ii), this means $\theta\le\arcsin r_g$.
\end{proof}

\begin{remark}
In a gradient space of dimension at least two, the angular
bound is tight. Equality holds when
\[
x=-r_g^2D,
\qquad
\|\mathbf p_{\perp}\|_2
=
r_gD\sqrt{1-r_g^2}.
\]
The guarantee concerns the raw combined gradient, before any
adaptive scaling applied by the optimizer.
\end{remark}

\newpage
\section{The CARA Algorithm}
\label{app:algorithm}

Algorithms~\ref{alg:cara}--\ref{alg:calibration} summarize CARA
for a generic centralized actor--critic learner with twin critics
$Q_{\phi_1},Q_{\phi_2}$, a TD loss $\mathcal L_{\mathrm{TD}}$, and a
target value estimate $\bar U$ (the target value network for
MASAC, and the target critic at the target policy's action for
MATD3; see Appendix~\ref{app:cara-targets}). Everything that is not listed is the base
learner's own update and is left unchanged. Algorithm~\ref{alg:cara}
is the training loop, Algorithm~\ref{alg:targets} builds the
counterfactual targets for one update, and
Algorithm~\ref{alg:calibration} selects the rollout horizon once,
before CARA is switched on.

\begin{algorithm}[h]
	\caption{Training with CARA}
	\label{alg:cara}
	\begin{algorithmic}[1]
		\Require base learner; perturbation radius $\delta$; anchors per
		update $N_a$; consistency threshold $\kappa$; CARA period $P$;
		strength $r_g$; scale smoothing $\beta$ and floor $\sigma_{\min}$;
		warm-up length $T_w$; total steps $T$ 
		\State Initialize the base learner and an empty replay buffer
		$\mathcal D$; create a separate simulator $\mathcal E'$ for
		counterfactual rollouts
		\For{$t=1,\ldots,T$}
		\State Act in the environment and store the transition in
		$\mathcal D$ together with the simulator state needed to
		restore it
		\If{$t<T_w$ \textbf{and} $t$ is a designated snapshot step}
		\State Save the current policies and $\bar U$, together with
		disjoint selection and holdout anchors and their restorable
		simulator states
		\EndIf
		\If{$t=T_w$}
		\State $h\gets$ \Call{CalibrateHorizon}{} \Comment{Algorithm~\ref{alg:calibration}}
		\State Initialize $\sigma$ from the median root-mean-square
		target over a few replay minibatches, using
		\Call{BuildTargets}{} with horizon $h$
		\EndIf
		\For{each critic update $u$ scheduled by the base learner}
		\State Sample a minibatch $\mathcal M\subset\mathcal D$
		\State Construct joint-action anchors
		$\mathbf a_v\sim\nu_\theta(\cdot\mid\mathbf o_v)$
		at the sampled observations, and detach them from
		the policy computation graph
		\State Compute $\mathcal L_{\mathrm{TD}}$ on $\mathcal M$ as
		the base learner does
		\If{$t>T_w$ \textbf{and} $u \bmod P=0$}
		\State $\mathcal B\gets$
		\Call{BuildTargets}{$\mathcal M,\mathbf a,h$}
		\Comment{Algorithm~\ref{alg:targets}}
		\If{$\mathcal B\neq\emptyset$}
		\State $D_{k,v}\gets
		\bigl(Q_{\phi_k}(x_v,\mathbf a_v^{+})
		-Q_{\phi_k}(x_v,\mathbf a_v^{-})\bigr)/2\delta$
		for $v\in\mathcal B$, $k=1,2$
		\State $\mathcal L_{\mathrm{CARA}}\gets
		\frac{1}{2|\mathcal B|}\sum_{v}\sum_{k}
		\ell_{\mathrm H}\bigl((D_{k,v}-\bar g_v)/\sigma\bigr)$
		\State $\lambda\gets r_g\,
		\|\nabla_\phi\mathcal L_{\mathrm{TD}}\|_2/
		\|\nabla_\phi\mathcal L_{\mathrm{CARA}}\|_2$
		(or $0$ if the denominator vanishes), held constant
		\State $\mathcal L\gets\mathcal L_{\mathrm{TD}}
		+\lambda\,\mathcal L_{\mathrm{CARA}}$
		\State $\sigma\gets\max\bigl\{\sigma_{\min},\,
		\beta\sigma+(1-\beta)\,
		\mathrm{RMS}_v(\bar g_v)\bigr\}$
		\Comment{after the loss is formed}
		\Else
		\State $\mathcal L\gets\mathcal L_{\mathrm{TD}}$
		\EndIf
		\Else
		\State $\mathcal L\gets\mathcal L_{\mathrm{TD}}$
		\EndIf
		\State Take one optimizer step on $\mathcal L$ for both critics
		\State Perform the base learner's remaining updates
		according to its original update rules and schedules
		\EndFor
		\EndFor
	\end{algorithmic}
\end{algorithm}

\begin{algorithm}[h]
	\caption{\textsc{BuildTargets}$(\mathcal M,\mathbf a,h)$}
	\label{alg:targets}
	\begin{algorithmic}[1]
		\State $\mathcal B\gets\emptyset$
		\For{each of $N_a$ transitions $v$ drawn from $\mathcal M$}
		\State Take the next focal agent $i$ and coordinate $j$ from a
		cycle over all coordinates of all agents
		\State $\mathbf a_v^{\pm}\gets
		(a_{v,i}\pm\delta e_j,\ \mathbf a_{v,-i})$
		\If{either perturbed action leaves $\mathcal A_i$}
		\State \textbf{continue} \Comment{only symmetric steps are used}
		\EndIf
		\For{$\ell=1,2$} \Comment{$K=2$ independent paired estimates}
		\State Draw fresh continuation noise $\xi_\ell$
		\For{$s\in\{+,-\}$}
		\State Restore $\mathcal E'$ to the stored state of $v$
		\State Execute $\mathbf a_v^{s}$, then follow the current
		policies with noise $\xi_\ell$ for up to $h-1$ further steps
		\State $G_h^{s}\gets$ discounted return in the base
		learner's reward convention, plus
		$\gamma^{h}\bar U(x_h^{s})$ if the branch survives all $h$
		steps
		\EndFor
		\State $\widehat g^{(\ell)}\gets(G_h^{+}-G_h^{-})/2\delta$
		\EndFor
		\State $\bar g_v\gets\tfrac12(\widehat g^{(1)}+\widehat g^{(2)})$
		\If{$\operatorname{sign}(\widehat g^{(1)})=
			\operatorname{sign}(\widehat g^{(2)})\neq0$ \textbf{and}
			$|\bar g_v|\ge\kappa\cdot\tfrac12|\widehat g^{(1)}-\widehat g^{(2)}|$}
		\State $\mathcal B\gets\mathcal B\cup
		\{(v,\mathbf a_v^{\pm},\bar g_v)\}$
		\EndIf
		\EndFor
		\State \Return $\mathcal B$ \Comment{targets carry no gradient}
	\end{algorithmic}
\end{algorithm}

\begin{algorithm}[!h]
	\caption{\textsc{CalibrateHorizon}}
	\label{alg:calibration}
	\begin{algorithmic}[1]
		\Require candidate horizons $\mathcal H$; warm-up snapshots;
		reference length $H_{\mathrm{ref}}$ and repeats $R_{\mathrm{ref}}$;
		minimum scored anchors $n_{\min}$; default horizon $h_0$
		\For{each warm-up snapshot}
		\State Load the saved policies, $\bar U$, and anchors
		\For{each anchor}
		\State Compute the candidate targets $\bar g_{v,h}$ for all
		$h\in\mathcal H$ from the same rollouts, as in
		Algorithm~\ref{alg:targets}
		\State Run $R_{\mathrm{ref}}$ paired rollouts of length
		$H_{\mathrm{ref}}$ without a bootstrap, using independent
		noise; record their mean slope $\bar g_v^{\mathrm{ref}}$ and
		standard error $\mathrm{SE}_v^{\mathrm{ref}}$
		\EndFor
		\EndFor
		\For{each $h\in\mathcal H$}
		\State $\mathcal S_h\gets$ selection anchors that pass the
		consistency filter at $h$ and satisfy
		$|\bar g_v^{\mathrm{ref}}|>2\,\mathrm{SE}_v^{\mathrm{ref}}$
		\State $S_h\gets$ fraction of $\mathcal S_h$ with
		$\operatorname{sign}(\bar g_{v,h})=
		\operatorname{sign}(\bar g_v^{\mathrm{ref}})$, and its
		smoothed standard error
		\EndFor
		\If{too few references are resolved, or no candidate has
			$|\mathcal S_h|\ge n_{\min}$}
		\State \Return $h_0$
		\EndIf
		\State $h_{\mathrm{best}}\gets\arg\max\{S_h:|\mathcal S_h|\ge n_{\min}\}$
		\State \Return the shortest $h$ with $|\mathcal S_h|\ge n_{\min}$
		and $S_h\ge S_{h_{\mathrm{best}}}-\mathrm{SE}(S_{h_{\mathrm{best}}})$
		\Comment{holdout anchors are only reported}
	\end{algorithmic}
\end{algorithm}
\paragraph{Instantiation for MASAC.}
Anchors are sampled from the current stochastic actors and
detached. Each branch keeps sampling from these actors after the
first action, so $\xi_\ell$ is the sampling noise of the rollout.
It is shared by the two branches of an estimate and redrawn for
each estimate, which lets the consistency test reject targets
dominated by rollout noise. Returns use the soft reward and the
target value network $\bar V$ as bootstrap (Appendix~\ref{app:cara-targets}). In
calibration, the reference averages $R_{\mathrm{ref}}=30$ noisy
repeats and counts as resolved when
$|\bar g_v^{\mathrm{ref}}|>2\,\mathrm{SE}_v^{\mathrm{ref}}$. 

\paragraph{Instantiation for MATD3.}
Anchors are the noise-free actions $\boldsymbol\mu_\theta(\mathbf o_v)$,
where the actor reads the critic's gradient, and the branches
follow $\boldsymbol\mu_\theta$ without exploration noise. Returns use
the plain reward and the clipped double-Q bootstrap (Appendix~\ref{app:cara-targets}),
so $\xi_\ell$ is only the target-smoothing draw, and the consistency
test checks sensitivity to smoothing rather than rollout noise.
Because the reference rollouts are deterministic, one repeat is
exact: we set $R_{\mathrm{ref}}=1$ and count a reference as
resolved when its slope is non-zero.

\begin{table}[h]
	\caption{Hyperparameters, shared by all tasks. A dash marks a
		setting that does not apply to that learner.}
	\label{tab:hparams}
	\centering
	\small
	\setlength{\tabcolsep}{5pt}
	\begin{tabular}{lll c c}
		\toprule
		& Hyperparameter & Symbol & MASAC & MATD3\\
		\midrule
		\multirow{14}{*}{\rotatebox{90}{\textit{Base learner}}}
		& Environment steps & $T$ & $3\times10^{5}$ & $3\times10^{5}$\\
		& Initial random-action steps & & $10^{3}$ & $10^{3}$\\
		& Minibatch size & $B$ & $128$ & $128$\\
		& Updates per $50$ environment steps & & $50$ & $50$\\
		& Discount factor & $\gamma$ & $0.99$ & $0.99$\\
		& Target update rate & $\tau$ & $0.005$ & $0.005$\\
		& Learning rate (Adam) & & $3\times10^{-4}$ & $3\times10^{-4}$\\
		& Actor hidden units & & $256$, $256$ & $256$, $256$\\
		& Critic hidden units (each twin) & & $256$, $256$ & $256$, $256$\\
		& Value network hidden units & & $256$, $256$ & --\\
		& Activation & & ReLU & ReLU\\
		& Initial temperature (learned) & $\alpha_0$ & $0.2$ & --\\
		& Exploration noise std & & -- & $0.1$\\
		& Target smoothing std / clip & $\tilde\sigma$ / $c$ & -- & $0.2$ / $0.5$\\
		& Actor and target update delay & & 1 & $2$\\
		\midrule
		\multirow{11}{*}{\rotatebox{90}{\textit{CARA}}}
		& Perturbation radius & $\delta$ & $0.05$ & $0.05$\\
		& Anchors per CARA update & $N_a$ & $8$ & $8$\\
		& Critic updates per CARA update & $P$ & $10$ & $10$\\
		& Paired estimates per anchor & $K$ & $2$ & $2$\\
		& Consistency threshold & $\kappa$ & $2$ & $2$\\
		& CARA strength & $r_g$ & $0.05$ & $0.05$\\
		& Scale smoothing & $\beta$ & $0.99$ & $0.99$\\
		& Scale floor & $\sigma_{\min}$ & $10^{-3}$ & $10^{-3}$\\
		& Minibatches to initialize $\sigma$ & & $20$ & $20$\\
		& Huber threshold & & $1$ & $1$\\
		& Warm-up before CARA & $T_w$ & $4\times10^{4}$ & $4\times10^{4}$\\
		\midrule
		\multirow{8}{*}{\rotatebox{90}{\textit{Calibration}}}
		& Snapshot interval & & $2\times10^{3}$ & $2\times10^{3}$\\
		& Snapshot window (steps) & & $22$K--$40$K & $22$K--$40$K\\
		& Selection / holdout anchors & & $300$ / $100$ & $300$ / $100$\\
		& Candidate horizons & $\mathcal H$ & $\{3,5,10\}$ & $\{3,5,10\}$\\
		& Default horizon & $h_0$ & $5$ & $5$\\
		& Reference length & $H_{\mathrm{ref}}$ & $50$ & $50$\\
		& Reference repeats & $R_{\mathrm{ref}}$ & $30$ & $1$\\
		& Minimum scored anchors & $n_{\min}$ & $20$ & $20$\\
		\bottomrule
	\end{tabular}
\end{table}
\newpage
\paragraph{Computational cost.}
Let $T$ denote the number of training environment steps and
$B$ the minibatch size. Write $c_{\mathrm{net}}$ for the
per-sample cost of a network forward and backward pass, and
$c_{\mathrm{env}}$ for the cost of a simulator step with
actor inference. Our MASAC implementation performs one
update per environment step on average after learning begins,
giving a training cost of
$\mathcal O\bigl(T(c_{\mathrm{env}}+Bc_{\mathrm{net}})\bigr)$.

After warm-up, CARA is applied once every $P$ critic updates.
Each application uses at most $N_a$ anchors, with $K$ paired
rollouts of two branches lasting up to $h$ steps. This requires
at most $2KN_ah$ additional simulator steps. Evaluating the
critic responses and computing the gradient norms adds
$\mathcal O(Bc_{\mathrm{net}})$ work for fixed $K$ and
$N_a\le B$. Thus, with
$T_{\mathrm{post}}=\max\{T-T_w,0\}$, where $T_w$ is the
warm-up length, the recurring overhead is
\[
\mathcal O\!\left(
\frac{T_{\mathrm{post}}}{P}
\left[2KN_ah\,c_{\mathrm{env}}+Bc_{\mathrm{net}}\right]
\right).
\]

Horizon calibration is performed once. Let $n_{\mathrm{cal}}$
be the total number of selection and holdout anchors across
all calibration snapshots, and let
$h_{\max}=\max\mathcal H$. Since candidate horizons share
rollout prefixes, their simulation cost depends on
$h_{\max}$ rather than the sum of the candidate horizons.
Including target-value evaluations at the candidate horizons,
the calibration cost is
\[
C_{\mathrm{cal}}
=
\mathcal O\!\left(
n_{\mathrm{cal}}
\left[
(2Kh_{\max}+2R_{\mathrm{ref}}H_{\mathrm{ref}})
c_{\mathrm{env}}
+
K|\mathcal H|c_{\mathrm{net}}
\right]
\right).
\]
For fixed calibration settings, this cost does not grow with
$T$. Apart from fixed setup costs and evaluation and checkpoint
overheads, the total training cost is therefore
\[
\mathcal O\!\left(
T(c_{\mathrm{env}}+Bc_{\mathrm{net}})
+
\frac{T_{\mathrm{post}}}{P}
(2KN_ah\,c_{\mathrm{env}}+Bc_{\mathrm{net}})
+
C_{\mathrm{cal}}
\right).
\]
CARA consequently retains linear scaling in $T$.

With $P=10$, $N_a=8$, and $K=2$, the additional rollout
budget averages at most $3.2h$ simulator steps per critic
update after warm-up, or $32$ steps when $h=10$.
Boundary rejection and early termination reduce this cost.
For a preallocated replay buffer of capacity $C$, storing
positions and velocities adds
$\mathcal O(C(n_q+n_v))$ memory, together with one episode-step
counter per transition. With one numerical thread per run,
our measured runtime was approximately $4$ hours for MASAC
and $5.5$--$6.5$ hours for CARA, an increase of
$38$--$62.5\%$.

\newpage
\section{Comparison with MATD3}
\label{app:matd3}

\begin{figure}[h]
	\centering
	\begin{subfigure}[t]{0.32\textwidth}
		\centering
		\includegraphics[width=\linewidth]{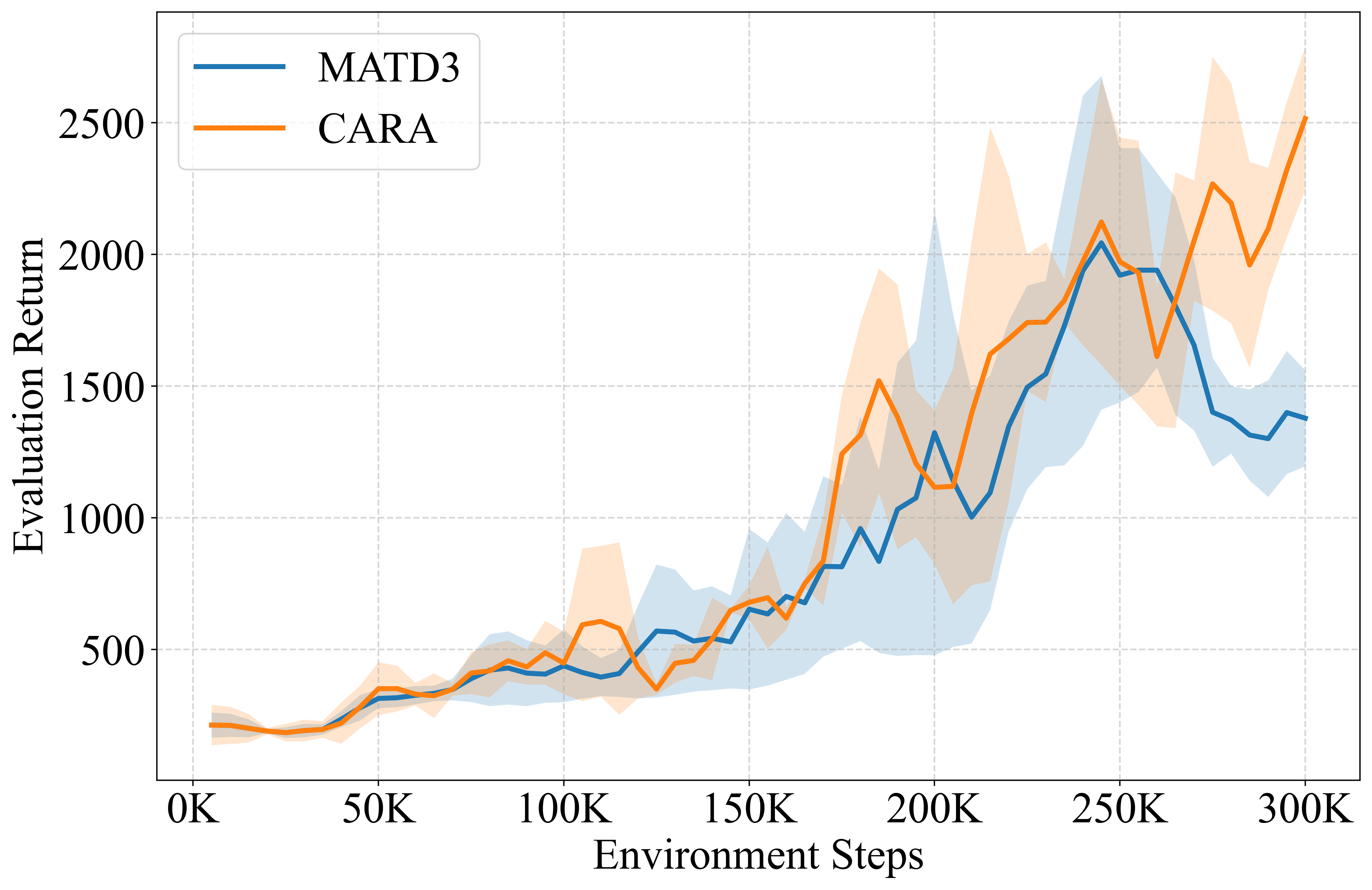}
		\caption{Hopper 3$\times$1}
		\label{fig:matd3-hopper}
	\end{subfigure}\hfill
	\begin{subfigure}[t]{0.32\textwidth}
		\centering
		\includegraphics[width=\linewidth]{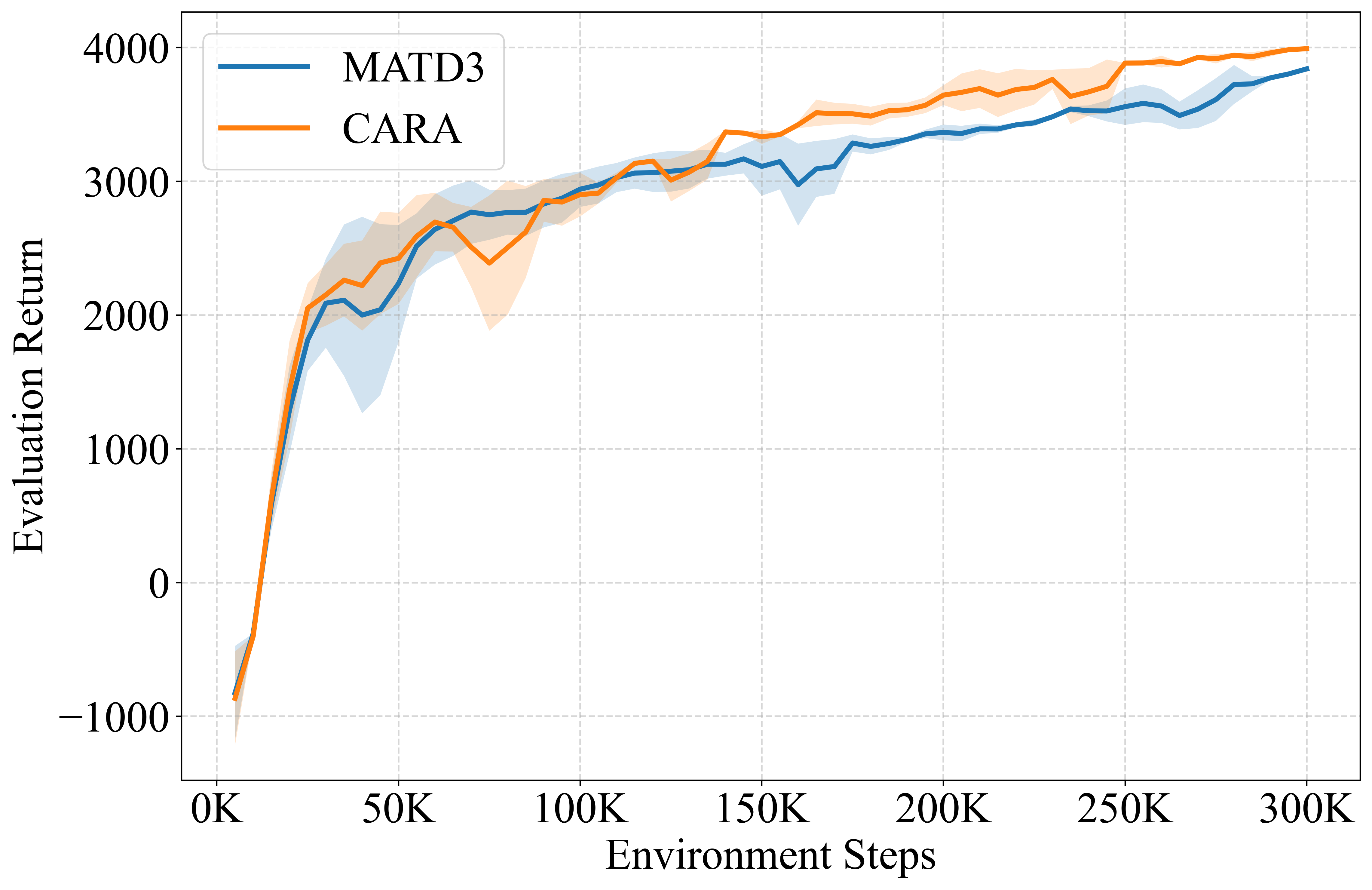}
		\caption{HalfCheetah 2$\times$3}
		\label{fig:matd3-hc23}
	\end{subfigure}\hfill
	\begin{subfigure}[t]{0.32\textwidth}
		\centering
		\includegraphics[width=\linewidth]{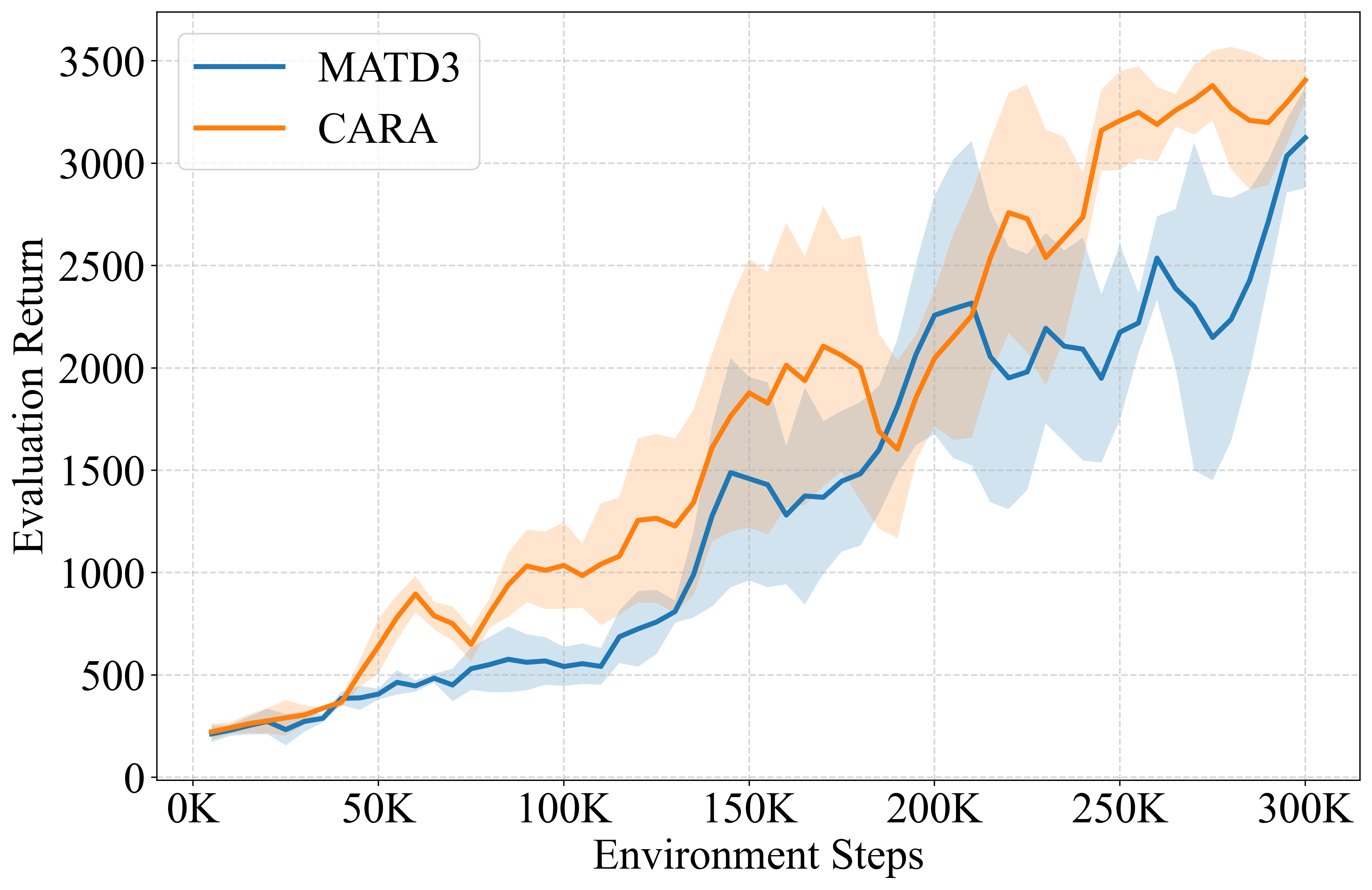}
		\caption{Walker2d 2$\times$3}
		\label{fig:matd3-walker}
	\end{subfigure}
	
	\vspace{2mm}
	
	\begin{subfigure}[t]{0.32\textwidth}
		\centering
		\includegraphics[width=\linewidth]{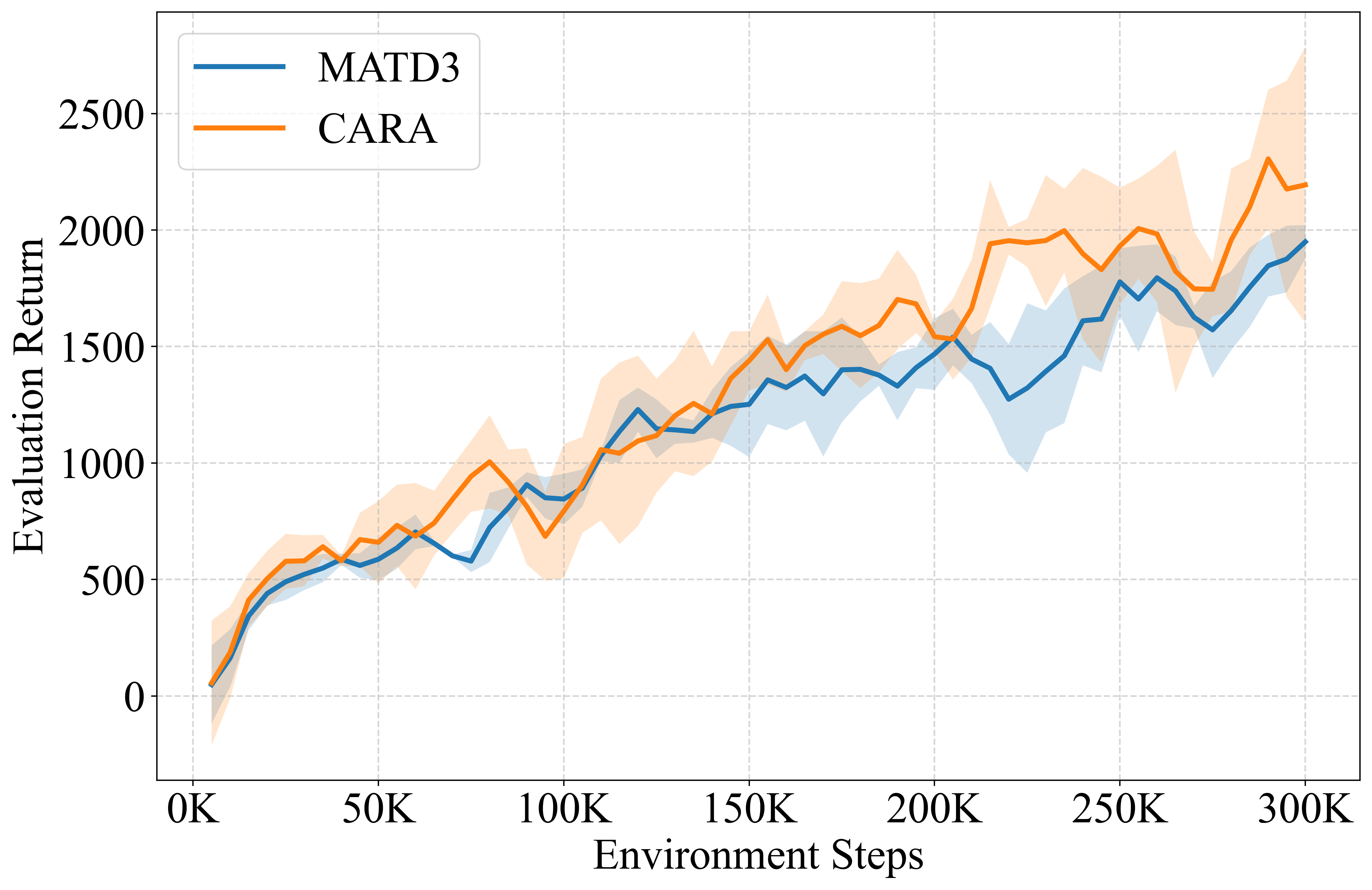}
		\caption{Ant 4$\times$2}
		\label{fig:matd3-ant}
	\end{subfigure}
	\caption{Evaluation return of MATD3 and CARA during training.
		Solid lines show the mean across seeds and shaded regions one
		standard deviation.}
	\label{fig:matd3-returns}
\end{figure}

\begin{table}[h]
	\caption{Final return, sample efficiency, and critic fidelity with
		MATD3 as the base learner (mean $\pm$ standard deviation across
		seeds). Final return is the mean evaluation return over the last
		50K steps. Normalized AUC is the area under the evaluation curve
		divided by the total number of training steps, which equals the
		average evaluation return over training; higher values mean
		faster learning. MATD3 rollouts are deterministic, so LAF is
		computed on all valid cases rather than resolved ones.
		$A_{\mathrm{pair}}$ is the within-state pairwise ordering
		accuracy. Both have a chance level of $0.5$. Better values are
		in bold.}
	\label{tab:matd3-results}
	\centering
	\small
	\setlength{\tabcolsep}{3pt}
	\begin{tabular}{llcccc}
		\toprule
		Task & Method & Final return & Norm.\ AUC & LAF (all) & $A_{\mathrm{pair}}$\\
		\midrule
		\multirow{2}{*}{Hopper 3$\times$1}
		& MATD3 & $1536.88\pm115.35$ & $847.01\pm240.30$ & $0.480\pm0.008$ & $0.502\pm0.009$\\
		& CARA  & $\mathbf{2044.99\pm136.30}$ & $\mathbf{988.18\pm91.08}$ & $\mathbf{0.610\pm0.020}$ & $\mathbf{0.592\pm0.012}$\\
		\midrule
		\multirow{2}{*}{HalfCheetah 2$\times$3}
		& MATD3 & $3673.41\pm45.40$ & $2943.72\pm55.19$ & $0.506\pm0.004$ & $0.492\pm0.007$\\
		& CARA  & $\mathbf{3740.85\pm50.40}$ & $\mathbf{2975.40\pm53.70}$ & $\mathbf{0.540\pm0.003}$ & $\mathbf{0.555\pm0.002}$\\
		\midrule
		\multirow{2}{*}{Walker2d 2$\times$3}
		& MATD3 & $2659.17\pm530.20$ & $1389.93\pm287.73$ & $0.502\pm0.005$ & $0.512\pm0.004$\\
		& CARA  & $\mathbf{3270.13\pm326.07}$ & $\mathbf{1735.39\pm391.23}$ & $\mathbf{0.553\pm0.020}$ & $\mathbf{0.560\pm0.009}$\\
		\midrule
		\multirow{2}{*}{Ant 4$\times$2}
		& MATD3 & $1929.81\pm170.20$ & $1328.13\pm10.70$ & $0.498\pm0.007$ & $0.492\pm0.006$\\
		& CARA  & $\mathbf{2010.91\pm226.70}$ & $\mathbf{1411.82\pm77.23}$ & $\mathbf{0.540\pm0.005}$ & $\mathbf{0.545\pm0.003}$\\
		\bottomrule
	\end{tabular}
\end{table}

When CARA is built on MATD3, the final return goes up by $15.5\%$
and the normalized AUC by $12.2\%$, averaged over the four tasks
(Table~\ref{tab:matd3-results}). On the fidelity side, plain MATD3
remains close to chance, whereas CARA lifts LAF from $0.497$ to
$0.561$, a gain of $6.4$ points, and $A_{\mathrm{pair}}$ from
$0.499$ to $0.563$, a gain of $6.4$ points. We did not include HalfCheetah 6x1 as both HalfCheetah environment is for the same locomotion movement, and we included MASAC on that.

\textbf{Deterministic learners:} Both the consistency test in CARA
and our resolved-case analysis assume that rollouts are noisy.
With a deterministic learner such as MATD3, two repeated branches
differ only in the target-smoothing draw at the bootstrap. The test
then has no rollout noise to filter, and a resolved subset cannot
be defined. Each target is exact for the policy that produced it,
yet it can still mislead when the dynamics are not smooth, for
example when a small step crosses a contact. A check designed for
this setting is left for future work, such as keeping a target
only if its sign stays the same under two perturbation radii.

\end{document}